\PassOptionsToPackage{table}{xcolor}
\documentclass{article}

\usepackage{iclr2027_conference,times}

\usepackage{amsmath,amsfonts,bm}

\def\eqref#1{equation~\ref{#1}}

\def\1{\bm{1}}

\DeclareMathAlphabet{\mathsfit}{\encodingdefault}{\sfdefault}{m}{sl}
\SetMathAlphabet{\mathsfit}{bold}{\encodingdefault}{\sfdefault}{bx}{n}

\usepackage{graphicx}
\usepackage{booktabs}
\usepackage{multirow}
\usepackage{amssymb}
\usepackage{amsthm}
\usepackage[table]{xcolor}
\usepackage{hyperref}
\usepackage{url}

\usepackage{xcolor}

\newtheorem{theorem}{Theorem}
\newcommand{\eg}{\textit{e.g.}}
\newcommand{\ie}{\textit{i.e.}}

\title{InvFace: Privacy-Preserving Face Recognition Using Identity-Distilling Inversion}
\author{Yichun Zhou$^{1}$\thanks{These authors contributed equally to this work.} \quad
Yuxi Mi$^{1}$\footnotemark[1] \quad
Jianqing Xu$^{2}$ \quad
Qiuyang Yuan$^{1}$ \quad
Xuan Zhao$^{1}$ \quad \\
\bfseries
Shouhong Ding$^{2}$ \quad
Rizen Guo$^{3}$ \quad
Jun Wang$^{3}$ \quad
Jingyun Zhang$^{3}$ \quad
Shuigeng Zhou$^{1}$\thanks{Corresponding author.}
\\
$^{1}$Fudan University \\
$^{2}$Youtu Lab, Tencent \\
$^{3}$WeChat Pay Lab33, Tencent
}

\iclrfinalcopy 

\begin{document}

\maketitle

\begin{abstract}

Sharing unprotected images for face recognition can expose sensitive visual information beyond what is needed for identity comparison. Existing protection methods transform face images into identity-preserving and visual-obscuring representations, yet their effectiveness is validated mainly empirically, leaving privacy disclosure unquantified. This paper proposes a stepwise paradigm that decomposes monolithic protection into explicit, atomic transitions whose cumulative effects are auditable. It is instantiated as a novel protection method, InvFace. InvFace performs identity-distilling inversion, where an identity-conditioned diffusion model, inverted without the identity condition, produces noise-like yet recognition-exploitable latents. This is followed by mirrored classifier-free guidance, which strengthens identity retention and disrupts direct recovery, and quantization, which makes the representation finite-valued. Taken together, this design admits information-theoretic bounds on visual disclosure beyond identity and generic reconstruction error. Extensive experiments show that InvFace matches leading prior works in recognition utility while providing stronger resistance to multiple reconstruction attacks.

\end{abstract}

\section{Introduction}
\label{sec:intro}

The widespread use of face recognition (FR) has raised growing concerns about privacy exposure. Modern FR systems often use a client-server architecture, requiring local face images to be shared with a recognition server. Sharing raw images can expose a person's visual appearance, sensitive as it reveals substantially more information than needed for identity comparison, \eg, demographic attributes such as gender and ethnicity. Increasingly, regulations~\citep{regulation2016regulation} call for minimizing information disclosure during recognition. This requires facial visual cues to be concealed and difficult to recover, giving rise to research on privacy-preserving face recognition (PPFR).

\begin{figure}[tbp]
  \centering
   \includegraphics[width=0.7\linewidth]{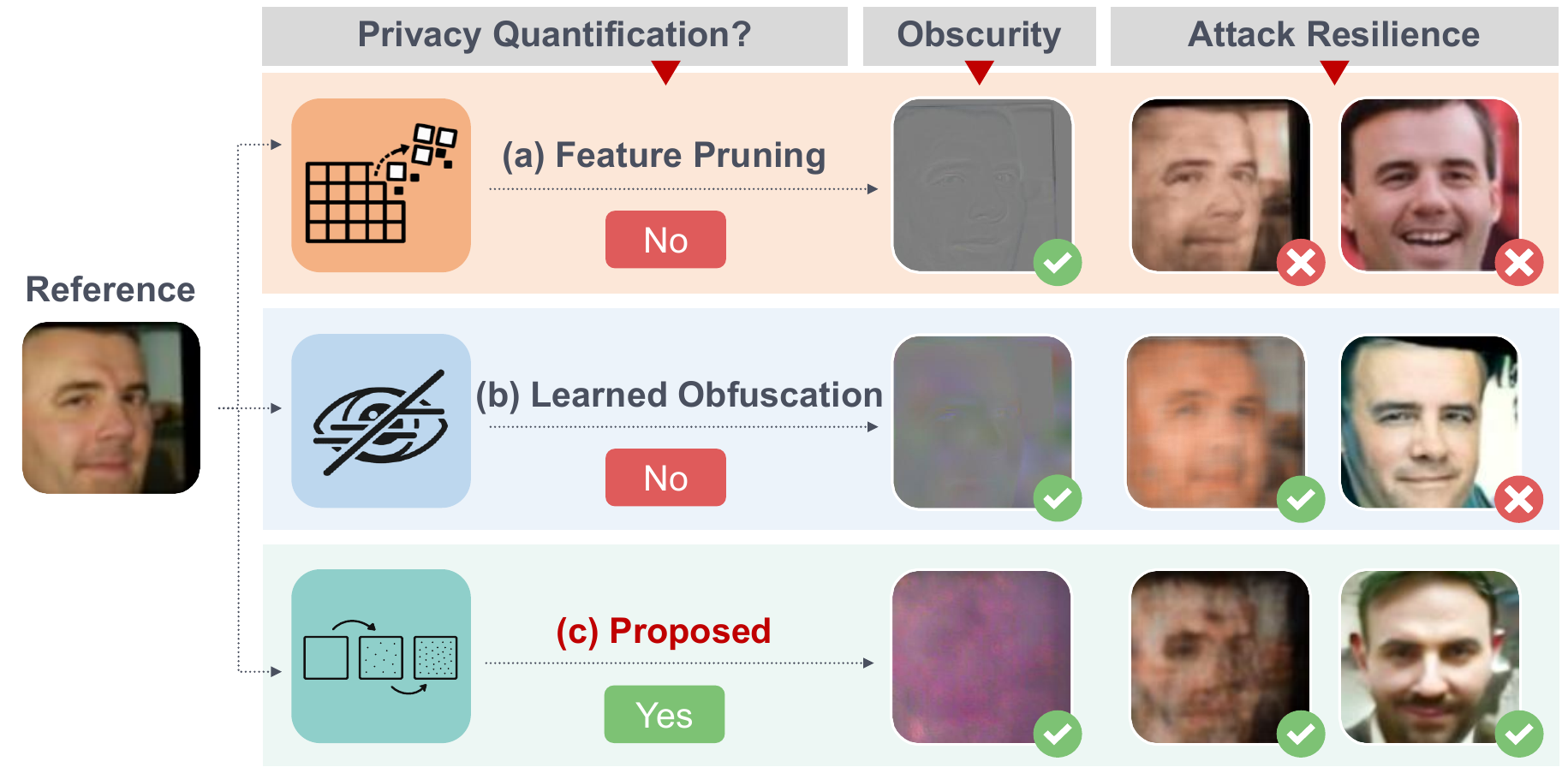}
    \caption{Comparison of transform-based PPFR paradigms. 
    Prior methods based on (a) feature pruning or (b) learned obfuscation lack explicit quantification of residual information disclosure and remain vulnerable to reconstruction attacks. (c) Our proposed stepwise paradigm enables privacy auditing and provides stronger resistance to reconstruction.
    }
   \label{fig:intro}   
   \vspace{-4mm}
\end{figure}

Prior PPFR studies fall into two broad groups. Cryptographic methods~\citep{ergun2014privacy,huang2023efficient} perform inference over encrypted data and offer theoretical privacy, but incur high computational costs. Transform-based methods turn images into protected representations that obscure visual content, commonly through feature pruning~\citep{wang2022privacy,mi2022duetface,mi2023privacy,dai2026fracface} (Fig.~\ref{fig:intro}(a)) or learned obfuscation~\citep{wang2023privacy,mi2024privacy} (Fig.~\ref{fig:intro}(b)). Despite improved efficiency, these methods share a gap in \textit{privacy quantification}: their visual obscurity is supported primarily by qualitative inspection and attack-specific evaluations, leaving unknown how much information beyond essential identity is released in the protected representation. This is problematic, as attackers may leverage residual information to recover the person's face (Fig.~\ref{fig:intro}(a-b)), rendering the protection ineffective. 

We propose a stepwise PPFR paradigm to address this gap. Prior works 
adopt monolithic end-to-end transformations, making privacy effect difficult to quantify. We instead decompose protection into sequential ``small-step'' transitions. Each transition preserves identity while incrementally obscuring visual cues through an explicit and atomic update, making their cumulative effect auditable. Accumulating the transition-wise effects 
characterizes residual variation along the trajectory, supporting the information-theoretic analysis of visual disclosure beyond identity,
as formalized in Sec.~\ref{subsec:method-privacy-auditing}.

We instantiate this paradigm through \textit{InvFace}, a novel transform-based PPFR method built on the \textit{inversion} of diffusion models (DMs). Inversion~\citep{song2020denoising} reverses the denoising trajectory of a trained DM to map images back to latents through sequentially explicit transitions. The resulting latents resemble noise but have been shown to retain rich semantics for tasks such as image editing~\citep{preechakul2022diffusion}. Beyond this established use, we find that inverting an identity-conditioned DM without the identity condition produces latents that preserve surprisingly precise identity information. When used as protected representations, this inversion is \textit{identity-distilling}: it progressively obscures visual cues and produces noise-like latents (Fig.~\ref{fig:intro}(c)), yet retains high recognition utility. We further propose \textit{mCFG}, a mirrored strategy of classifier-free guidance (CFG)~\citep{ho2022classifier}, to improve the inversion trajectory. InvFace incurs an average accuracy drop of only 1\% from the unprotected baseline, on par with leading state-of-the-arts (SOTAs). To our knowledge, it is the first method to exploit diffusion latents as PPFR protected representations.

We further enable privacy quantification by quantizing the inverted latents. Quantization makes the protected representation finite-valued, while the explicit inversion transitions allow residual variation to be audited and accumulated along the trajectory. Together, these properties yield an information-theoretic upper bound on visual disclosure beyond identity and a corresponding lower bound on the reconstruction error incurred by generic attacks. Experiments also show that InvFace outperforms SOTAs in resistance to multiple reconstruction attacks.

In summary, this paper presents three-fold contributions: 1) We introduce a novel PPFR paradigm that decomposes the protection process into a sequence of explicit, auditable transitions; 2) We instantiate this paradigm as \textit{InvFace}, where identity-distilling diffusion inversion produces identity-preserving and visual-obscuring representations; 3) We establish an attack-agnostic analytical form that bounds visual disclosure and reconstruction error without relying on specific attack models.

\section{Related Work}
\label{sec:related-work}

\subsection{Privacy-Preserving Face Recognition}

PPFR has advanced significantly over the past decade. Existing methods fall into two categories.

\noindent \textbf{Cryptographic methods.} They perform identity comparison in the encrypted domain, employing mainly homomorphic encryption~\citep{sadeghi2009efficient,huang2023efficient,ibarrondo2023grote,erkin2009privacy,ao2025cryptoface}, secure multi-party computation~\citep{ma2019lightweight,xiang2016privacy,yang2018efficient}, and other cryptographic primitives~\citep{kou2021efficient,ergun2014privacy,abdalla2015simple}. These methods offer strong privacy guarantees, yet incur substantial computational costs and latency that limit their application.

\noindent \textbf{Transform-based methods.} They map face images into protected representations whose visual content is obscured. Pioneering works employ differential privacy~\citep{chamikara2020privacy,li2019privacy,mao2018privacy,zhang2020privacy}, identity clustering~\citep{honda2015study}, instance mixing~\citep{huang2020instahide}, and feature compression~\citep{chanyaswad2016discriminant,kevenaar2005face,mireshghallah2021not,sun2022privacy}, which often indiscriminately obfuscate visual and identity features and therefore compromise recognition utility. Recent studies target the most visually informative features of an image. One stream of work is based on frequency feature pruning~\citep{wang2022privacy,ji2022privacy,mi2022duetface,mi2023privacy,dai2026fracface}, where images are mapped to the frequency domain to remove the most human-perceivable low-frequency components. Other works train obfuscation models based on adversarial learning~\citep{mi2024privacy,wang2023privacy,jin2024faceobfuscator} or steganography~\citep{baluja2017hiding,yuan2022pro} to suppress visual cues or inject disruptive features. Despite their success, existing methods often lack \textit{privacy quantification}, \ie, a principled way to measure the residual information beyond essential identity that remains in the protected representation, and may hence be prone to attacks. 

\subsection{Diffusion Inversion}

Diffusion inversion~\citep{song2020denoising,rombach2022high} reverses the generation trajectory of a trained DM to progressively corrupt an image with \textit{learned} noise into a noise-like latent. Importantly, it is distinct from forward diffusion~\citep{ho2020denoising}, which corrupts images randomly. The latent preserves rich structural semantics~\citep{preechakul2022diffusion,kwon2022diffusion}. Established uses leverage the latent to generate new images for downstream tasks such as face editing~\citep{kim2022diffusionclip,mokady2023null} and face swapping~\citep{gu2023photoswap,yoo2024inversion}. However, inverted latent is rarely retained as final representation without subsequent generation. We instead use it as protected PPFR representations. To our knowledge, it is a role unexplored in prior work. 

\begin{figure*}[tbp]
  \centering
   \includegraphics[width=\linewidth]{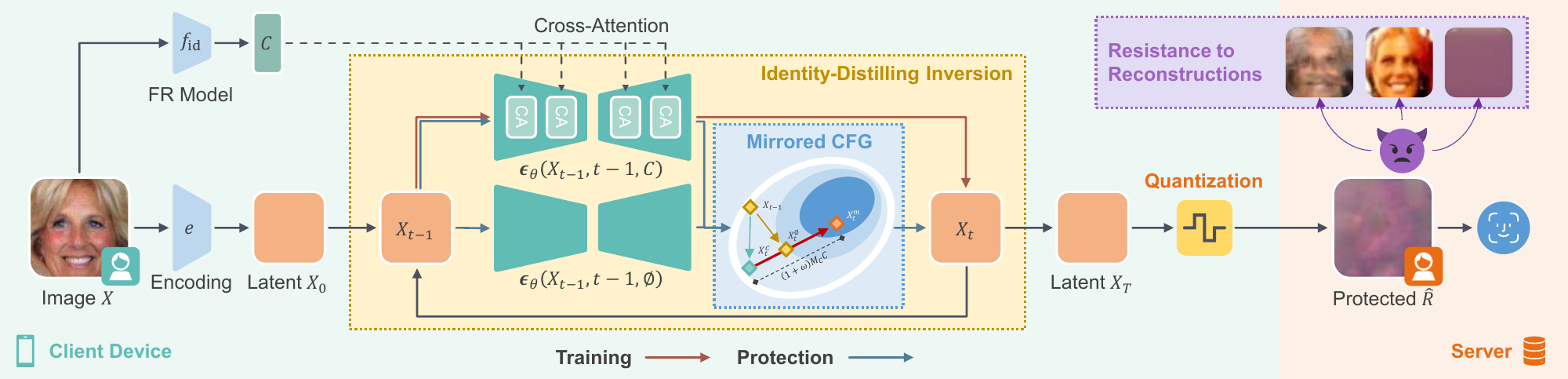}
    \caption{Pipeline of InvFace. It follows a stepwise paradigm that supports privacy quantification. At each transition, an identity-conditioned DM performs identity-distilling inversion that progressively transforms an image into identity-preserving and visual-obscuring latents. Mirrored CFG prevents trajectory reversal and strengthens identity retention. The terminal latent is quantized and transmitted to the server for recognition. It is resilient to multiple reconstruction attacks. 
    }
   \label{fig:pipeline}
   \vspace{-4mm}
\end{figure*}

\section{Methodology}
\label{sec:method}

This section describes the proposed PPFR method, \textit{InvFace}. It maps face images along an identity-distilling inversion trajectory into visually obscured yet identity-preserving latents, which serve as protected representations amenable to privacy quantification. Fig.~\ref{fig:pipeline} illustrates its overall pipeline.

\subsection{Preliminaries}
\label{subsec:preliminary}

Diffusion processes~\citep{ho2020denoising,song2020denoising} model the transitions between images and noise. Among them, \textit{forward diffusion} stochastically and progressively corrupts an image through
\begin{equation}
\label{eq:step-forward}
    q_t := q(X_t\mid X_{t-1}) = \mathcal{N} \left( \sqrt{\alpha_t}X_{t-1}, (1-\alpha_t)\mathbf{I} \right),
\end{equation}
where $\alpha_t$ is determined by the noise schedule, $\bar{\alpha}_t=\prod_{i=1}^{t}\alpha_i$.

Given an optional condition $C$, with $\emptyset$ the null condition, a trained DM $\boldsymbol{\epsilon}_{\theta}$ deterministically samples a cleaner state via
\begin{equation}
\label{eq:step-sample}
    p_t(X_t;C) = \sqrt{\bar{\alpha}_{t-1}}\hat X_0^{(t)} + \sqrt{1-\bar{\alpha}_{t-1}} \boldsymbol{\epsilon}_{\theta}(X_t,t,C),
\end{equation}
where $\hat X_0^{(t)} = \frac{ X_t- \sqrt{1-\bar{\alpha}_t} \boldsymbol{\epsilon}_{\theta}(X_t,t,C)}{\sqrt{\bar{\alpha}_t}}$.

\textit{Diffusion inversion} proceeds in the opposite direction,
\begin{equation}
\label{eq:step-inverse}
    r_t(X_{t-1};C) = \sqrt{\bar{\alpha}_t}\hat X_0^{(t-1)} + \sqrt{1-\bar{\alpha}_t} \boldsymbol{\epsilon}_{\theta}(X_{t-1},t-1,C).
\end{equation}
Crucially, $r_t$ approximately reverses $p_t$, 
\begin{equation}
    \label{eq:approx-reverse}
    \bigl(p_1\circ\cdots\circ p_T\bigr)
    \left(
        \bigl(r_T\circ\cdots\circ r_1\bigr)(X_0)
    \right)
    \approx X_0.
\end{equation}
For efficiency, $q_t, p_t, r_t$ are usually implemented in the encoded space of a pretrained VAE $e:X\mapsto z$~\citep{rombach2022high}. We omit this encoding and use $X_t$ for simplicity.
\subsection{Motivation}
\label{subsec:method-motivation}

The general goal of transform-based PPFR is to establish a privacy transformation $\mathcal{T}: X\mapsto R$ that maps a face image $X$ into an \textit{identity-preserving} and \textit{visual-obscuring} representation $R$. In prior work, 
identity retention is routinely quantified by FR performance, whereas visual obscurity is assessed primarily through visualizations and results from proxy attacks, leaving the residual cues in $R$ unaudited. An attacker may exploit these cues through the following generic reconstruction objective, where $d$ is a task-specific measure of reconstruction fidelity:
\begin{equation}
    \label{eq:generic-attack-goal}
    g^{*} = \arg\min_{g} \mathbb{E}_{X,R} \left[ d\bigl(X,g(R)\bigr) \right].
\end{equation}

We formulate the PPFR goal from an information-theoretic perspective.
Let $S$ denote the identity determined by $X$. Using the chain rule of mutual information~\citep{cover1999elements}, we can decompose the information about $X$ retained in $R$, $I(X;R)$, into two parts: \textit{identity} information essential for recognition, $I(S;R)$, and \textit{residual} information about $X$ beyond identity, $I(X;R\mid S)$:
\begin{equation}
    \label{eq:info-decomposition}
    I(X;R) = \underbrace{I(S;R)}_{\text{identity}} + \underbrace{I(X;R\mid S)}_{\text{residue (privacy risk)}}.
\end{equation}
Privacy quantification thus reduces to bounding $I(X;R\mid S)$.

Such a bound is difficult for monolithic transformations in prior works, such as feature pruning~\citep{mi2022duetface} or learned obfuscation~\citep{yuan2022pro}, whose information propagation is analytically intractable. 
We instead decompose $\mathcal{T}$ into sequential ``small-step'' state transitions:
\begin{equation}
    \label{eq:stepwise-transform}
    \mathcal{T}=\mathcal{T}_n\circ\cdots\circ\mathcal{T}_1,
\end{equation}
where each $\mathcal{T}_i$ is designed to preserve identity while corrupting visual information in a small, \textit{auditable} increment. Their effects collectively support a tractable analysis of the upper bound on $I(X;R\mid S)$.

\begin{figure}[tbp]
    \centering
    \includegraphics[width=\linewidth]{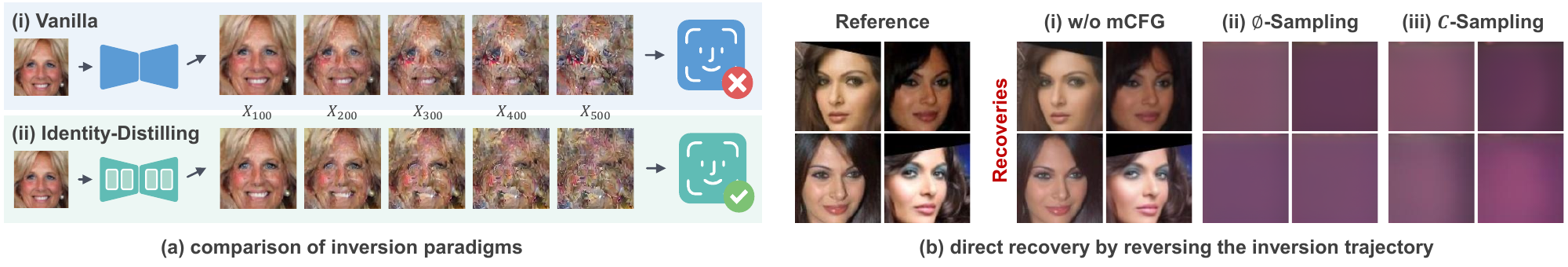}
    \caption{(a) \textbf{Comparison of inversion paradigms.} Both progressively obscure visual cues. Inversion through a vanilla DM yields poor recognition utility, whereas identity-distilling inversion preserves utility with comparable visual obscurity. (b) \textbf{Direct recovery by reversing the inversion trajectory.} Recovery from inversion without mCFG discloses the reference faces. Sampling mCFG-inverted latents through the unconditional and identity-conditioned branches, respectively, fails to recover the reference faces. 
    }
    \label{fig:inversion-and-recovery}
    \vspace{-4mm}
\end{figure}

\subsection{Identity-Distilling Diffusion Inversion}
\label{subsec:method-inversion}

We instantiate the proposed stepwise transformation through diffusion inversion:
\begin{equation}
    X_T=(r_T\circ\cdots\circ r_1)(X).
\end{equation}

These explicit transitions naturally support stepwise privacy auditing as discussed in Sec.~\ref{subsec:method-privacy-auditing} and progressively obscure visual cues as illustrated in Fig.~\ref{fig:inversion-and-recovery}(a). Approximate reversibility suggests that $X_T$ can preserve the semantics of $X$. However, inversion through a vanilla DM produces $X_T^v$ with poor recognition utility, as shown in Tab.~\ref{tab:noise-compare}.

We hypothesize that this gap arises from how identity is organized in the inverted latent. A vanilla DM is agnostic to which semantics are identity-discriminative. Consequently, $X_T^v$ may retain identity globally, but not in a form easily \textit{accessible} to an FR model $f$:
\begin{equation}
\label{eq:vanilla-identity-usability}
    I\bigl(S;f(X_T^v)\bigr) \ll I(S;X_T^v) \approx I(S;X).
\end{equation}

We propose \textit{identity-distilling inversion} to improve this accessibility. Let $C$ be an explicit, FR-exploitable descriptor of identity $S$, and $X_T^C$ the inverted latent obtained with $C$. 
Conditioning the DM on $C$ may encourage its trajectory to organize identity information encoded by $C$ separately from the residual information:
\begin{equation}
\label{eq:cond-id-decompose}
    I(S;X) \approx I(S;X_T^C,C) = I(S;C)+I(S;X_T^C\mid C).
\end{equation}

During protection, we replace $C$ with the null condition $\emptyset$. Since $\emptyset$ carries no identity information, the identity-preserving property of inversion gives
\begin{equation}
    I(S;X) \approx I(S;X_T^\emptyset,\emptyset) = I(S;X_T^\emptyset).
\end{equation}
The identity semantics organized through $C$ are expected to induce an identity-aligned component in $X_T^\emptyset$, which is accessible to FR models. The following result formalizes this mechanism.

\begin{theorem}
\label{thm:identity-transfer}
Under the conditions detailed in Appendix B, the terminal inverted latents satisfy
\begin{equation}
    \label{eq:explicit-decompose}
    X_T^\emptyset \simeq X_T^C+M_C\,C,
\end{equation}
where $M_C$ accumulates the condition-induced displacements along the full inversion trajectory.
\end{theorem}

Since $C$ is FR-exploitable, $M_C\,C$ explains why identity in $X_T^\emptyset$ remains accessible to recognition. The proof is provided in Appendix B.

Concretely, we extract $C$$=$$f_{\mathrm{id}}(X)$ using a pretrained FR model and inject it into the DM $\boldsymbol{\epsilon}_{\theta}$ through cross-attention. We randomly drop $C$, yielding $\tilde{C}\in\{C,\emptyset\}$, and optimize:

\begin{equation}
\label{eq:conditional-dm-training}
    \mathcal{L} = \mathbb{E}_{X,t,\boldsymbol{\epsilon},\widetilde C}    \left[ \left\| \boldsymbol{\epsilon} - \boldsymbol{\epsilon}_{\theta} (X_t,t,\widetilde C) \right\|_2^2 \right], \boldsymbol{\epsilon}\sim\mathcal{N}(\mathbf{0},\mathbf{I}).
\end{equation}
During protection, we invert $X$ under the null condition $\emptyset$:
\begin{equation}
\label{eq:identity-distilling-inversion}
    X_T^\emptyset = \bigl( r_T(\cdot;\emptyset) \circ\cdots\circ r_1(\cdot;\emptyset) \bigr)(X).
\end{equation}
The resulting $X_T^\emptyset$ serves as $R$. Fig.~\ref{fig:inversion-and-recovery}(a) exhibits its comparable obscurity to that of the vanilla inversion, yet Tab.~\ref{tab:noise-compare} quantifies its substantially higher recognition utility. 

\begin{figure}[tbp]
    \centering
    \includegraphics[width=0.6\linewidth]{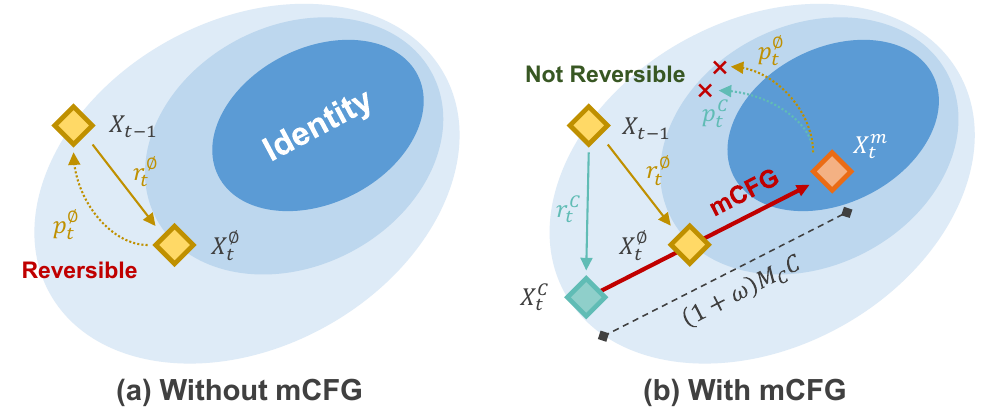}
    \caption{Conceptual effect of mCFG. Blue intensity encodes identity concentration. 
    (a) Without mCFG, $X_t^\emptyset$ is reversible. (b) mCFG extrapolates along the identity-dependent direction, strengthening identity in $X_t^m$ while
    preventing branch-wise reversal.}
    \label{fig:effect-mcfg}
    \vspace{-4mm}
\end{figure}

\subsection{Mirrored Classifier-Free Guidance}
\label{subsec:method-mcfg}

Identity-distilling inversion nevertheless remains prone to trajectory reversal. 
Since the recognition server trains and distributes the DM, it may approximately reverse $X_T^{\emptyset}$ through the corresponding sampling trajectory (Eq.~\ref{eq:approx-reverse}) and reconstruct $X$ (Fig.~\ref{fig:inversion-and-recovery}(b)):
\begin{equation}
\label{eq:direct-dm-recovery}
    X_0 = \bigl( p_1(\cdot;\emptyset) \circ\cdots\circ p_T(\cdot;\emptyset) \bigr)(X_T^{\emptyset}) \approx X.
\end{equation}

To break this trajectory correspondence while retaining recognition utility, we draw inspiration from classifier-free guidance ~\citep{ho2022classifier}. During sampling, standard CFG strengthens condition adherence by combining $C$-conditioned and unconditional predictions:
\begin{equation}
\label{eq:standard-cfg}
    \boldsymbol{\epsilon}_{\mathrm{cfg}} = (1+\omega) \boldsymbol{\epsilon}_{\theta}(X_t,t,C) - \omega \boldsymbol{\epsilon}_{\theta}(X_t,t,\emptyset),
\end{equation}
where $\omega\geq0$ is the guidance scale. 
As inversion reverses sampling, we propose \textit{mirrored CFG} (mCFG), which retains the two-branch form but exchanges their roles:
\begin{equation}
\label{eq:mcfg}
    \boldsymbol{\epsilon}_{m} = (1+\omega) \boldsymbol{\epsilon}_{\theta}(X_t,t,\emptyset) - \omega \boldsymbol{\epsilon}_{\theta}(X_t,t,C).
\end{equation}

Because the inversion update is affine in the predicted noise, mCFG induces the transition,
\begin{equation}
\label{eq:step-mcfg}
    r_t^{m} = (1+\omega)r_t^{\emptyset} - \omega r_t^C = r_t^{\emptyset} + \omega \bigl(r_t^{\emptyset}-r_t^C\bigr).
\end{equation}
Composing these transitions in place of those in Eq.~\ref{eq:identity-distilling-inversion} gives the mCFG-inverted latent $X_T^{m}$. We next analyze the resistance of $X_T^{m}$ to recovery via either branch. Under the same conditions as Thm.~\ref{thm:identity-transfer}, accumulating mCFG transitions yields
\begin{equation}
\label{eq:mcfg-explicit-decompose}
    X_T^{m}\simeq X_T^\emptyset+\omega M_C\,C\simeq X_T^C+(1+\omega)M_C\,C.
\end{equation}

For $\omega>0$, $X_T^{m}$ generally coincides with neither $X_T^\emptyset$ nor $X_T^C$, preventing either individual branch from retracing its inversion trajectory. Fig.~\ref{fig:inversion-and-recovery}(b) confirms this failure even when $C$-conditioned recovery is granted exact $C$. In practice, $C$ is extracted from the local $X$ and never released. Attackers thus can only estimate it, and the resulting error accumulates across reversal steps, preventing faithful recovery. The same limitation applies to joint reversal, as detailed in Sec.~\ref{subsec:exp-addi-recon}. 

Importantly, mCFG can further \textit{improve} recognition utility by strengthening the identity-dependent component of the inverted latent. Conceptually, it extrapolates from $X_T^C$ beyond $X_T^\emptyset$ along the identity-dependent direction, as illustrated in Fig.~\ref{fig:effect-mcfg}. Indeed, Eq.~\ref{eq:mcfg-explicit-decompose} shows that this extrapolation amplifies the FR-exploitable term $M_C\,C$ by a factor of $(1+\omega)$, yielding a recognition gain (Tab.~\ref{tab:noise-compare}).

\subsection{Privacy-Bounded Quantization}
\label{subsec:method-privacy-auditing}

We now quantify the residual information disclosed by the protected representation. Combined with mCFG, identity-distilling inversion
expresses the transformation as a sequence of explicit transitions, $R=(r_T^{\mathrm m}\circ\cdots\circ r_1^{\mathrm m})(X)$.
Local state and condition sensitivities, together with their cross moments, characterize how within-identity variation propagates through these transitions. Their composition yields variance budgets for intermediate and terminal representations.
Since $R$ is a continuous-valued latent, its information bound can be infinite~\citep{cover1999elements}. To obtain a finite-valued release, we simply quantize $R$:
\begin{equation}
\label{eq:quantization}
\hat R=Q_{\Delta}\bigl(\operatorname{clip}(R,-B,B)\bigr),
\qquad
\Delta=\tfrac{2B}{2^b-1},
\end{equation}
where $B$, $b$, and $\Delta$ denote the clipping range, bit depth, and the resulting quantization granularity, respectively. The quantized $\hat R$ is released as the final protected representation.

Let $V_S=(\sqrt{\mathcal B_T}+\Delta/2)^2$, where $\mathcal B_T$ is the terminal budget obtained from the recursion in Appendix B. We then have the following information bound.
\begin{theorem}
    \label{thm:leakage-bound}
    Under the conditions detailed in Appendix B, an $n$-dimensional $\hat R$ satisfies
    \begin{equation}
        \label{eq:leakage-bound}
        I(X;\hat R\mid S)\leq U_{\Delta}:=\frac{n}{2}\ln\left[\frac{\pi e}{6}\left(1+\frac{12V_S}{\Delta^2}\right)\right].
    \end{equation}
\end{theorem}

For the generic reconstruction attack in Eq.~\ref{eq:generic-attack-goal}, we further translate this information bound into a lower bound on reconstruction error. For a reconstruction fidelity measure $d$, let $\smash{\mathcal{D}_{X\mid S}^{(d)}(u)}$ denote the minimum reconstruction error achievable using at most $u$ nats of information beyond identity.

\begin{theorem}
\label{thm:reconstruction-bound}
Even when identity $S$ is available to the attacker, the optimal reconstruction satisfies
\begin{equation}
\label{eq:reconstruction-bound}
    \inf_g
    \mathbb{E}
    \left[
        d\bigl(X,g(\hat R,S)\bigr)
    \right]
    \geq
    \mathcal{D}_{X\mid S}^{(d)}(U_{\Delta}).
\end{equation}
\end{theorem}

Detailed proofs and numerical evaluations are provided in Appendix B. Empirical plug-in estimates yield an information upper bound of $7.23$ bits/coordinate and reconstruction-error lower bounds of $0.156$ and $1.39\times10^{-27}$ for feature and semantic recovery, respectively. These estimates illustrate a computable, attack-agnostic framework for privacy analysis. The bounds remain conservative: the information bound does not exploit inter-coordinate correlations, while the reconstruction bounds allow information to be optimally allocated for recovery. Modeling these correlations or the retained attack-relevant information could further tighten the bounds, which we leave to future work.
\section{Experiments}
\label{sec:exp}
\begin{table*}[tbp]
\centering
\caption{Recognition utility of InvFace, the unprotected baseline, and SOTA PPFR methods. Results under matched training datasets and backbones are taken from the original papers.}
\label{tab:compare-SOTA}
\small
\resizebox{\linewidth}{!}{%
\begin{tabular}{l|c|ccccc|cc}
\toprule
\textbf{Method} & \textbf{Venue} & \textbf{LFW} & \textbf{CFP-FP} & \textbf{AgeDB} & \textbf{CPLFW} & \textbf{CALFW} & \textbf{IJB-B} & \textbf{IJB-C} \\
\midrule
ArcFace
& CVPR 19 & 99.77 & 98.30 & 97.88 & 92.77 & 96.05 & 94.13 & 95.60 \\
\midrule
PEEP
& CS 20 & 98.41 & 74.47 & 87.47 & 79.58 & 90.06 & 5.82  & 6.02  \\
InstaHide
& ICML 20 & 96.53 & 83.20 & 79.58 & 81.03 & 86.24 & 61.88 & 69.02 \\
Cloak
& WWW 21 & 98.91 & 87.97 & 92.60 & 83.43 & 92.18 & 33.58 & 33.82 \\
PPFR-FD
& AAAI 22  & 99.69 & 94.85 & 97.23 & 90.19 & 95.60 & 92.93 & 94.07 \\
DCTDP
& ECCV 22 & 99.77 & 96.97 & 97.72 & 91.37 & 96.05 & 93.29 & 94.43 \\
DuetFace
& MM 22 & 99.82 & 97.79 & 97.93 & 92.35 & 96.10 & 93.66 & 95.30 \\
ProFace
& MM 22 & 98.27 & 93.77 & 92.81 & 88.17 & 93.20 & 69.39 & 72.96 \\
PartialFace
& ICCV 23 & 99.80 & 97.63 & 97.79 & 92.03 & 96.07 & 93.64 & 94.93 \\
AdvFace
& CVPR 23 & 98.45 & 92.21 & 92.57 & 83.73 & 93.62 & 70.21 & 74.39 \\
FaceObfuscator
& USENIX 24 & 99.68 & 97.57 & 97.65 & 91.33 & 95.83 & 92.93 & 94.57 \\
MinusFace
& CVPR 24 & 99.78 & 96.92 & 97.57 & 91.90 & 95.90 & 93.37 & 94.70 \\
FracFace
& NeurIPS 25 & 99.69 & 96.14 & 97.76 & 93.16 & 93.92 & 92.42 & 94.09 \\
\rowcolor{gray!15} \textbf{InvFace}                        & (ours) & 99.70 & 96.16 & 97.58 & 90.67 & 95.83 & 92.54 & 94.42 \\
\bottomrule
\end{tabular}
}

\end{table*}

\begin{figure*}[tbp]
  \centering
   \includegraphics[width=\linewidth]{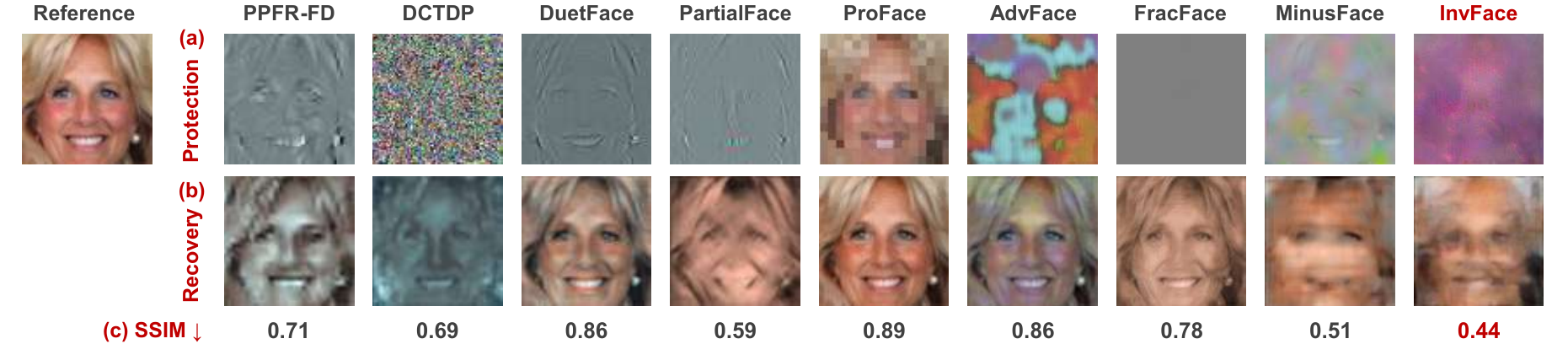}
    \caption{Visualization and feature reconstruction results for InvFace and 8 SOTAs. (a) Protected representations $\hat{R}$, mapped to the image domain when necessary. (b) Reconstructions produced by a method-specific U-Net model. (c) Dataset-averaged SSIM scores. InvFace obscures facial structures in $\hat{R}$ and yields the least faithful reconstruction, with the lowest SSIM. 
    }
   \label{fig:compare_SOTAs}   
   \vspace{-4mm}
\end{figure*}

\subsection{Experimental Setup}
\label{subsec:exp-setup} 

InvFace uses IDiff-Face~\citep{boutros2023idiff} in the VQ-VAE latent space~\citep{rombach2022high}, conditions it on embeddings from a
lightweight MobileFaceNet~\citep{chen2018mobilefacenets} distilled from
a pretrained ElasticFace teacher~\citep{boutros2022elasticface}, and trains IR-50~\citep{he2016deep} on protected representations. The diffusion model is trained on MS1Mv2~\citep{guo2016ms}, and recognition is evaluated on LFW~\citep{huang2008labeled}, CFP-FP~\citep{sengupta2016frontal}, AgeDB~\citep{moschoglou2017agedb}, CPLFW~\citep{zheng2018cross}, CALFW~\citep{zheng2017cross}, IJB-B~\citep{whitelam2017iarpa}, and IJB-C~\citep{maze2018iarpa}. Unless otherwise specified, we use endpoint $T=500$ with 10 strided DDIM updates, $\omega=5.0$, $B=3$, and $b=8$. Full training protocols and baseline configurations are provided in Appendix A.

We compare against the unprotected ArcFace~\citep{deng2019arcface} baseline and 12 representative PPFR methods~\citep{chamikara2020privacy,mireshghallah2021not,huang2020instahide,wang2022privacy,ji2022privacy,mi2022duetface,mi2023privacy,dai2026fracface,yuan2022pro,wang2023privacy,jin2024faceobfuscator,mi2024privacy} spanning perturbation, feature pruning, and learned obfuscation.

\subsection{Recognition Performance}
\label{subsec:exp-recognition}

We compare InvFace with the unprotected baseline and 12 PPFR SOTAs in terms of recognition utility in Tab.~\ref{tab:compare-SOTA}. For SOTAs trained on the same dataset and backbone, we report results from their original papers. Earlier methods, including PEEP, Cloak, and InstaHide, suffer precipitous performance declines, primarily because they indiscriminately corrupt identity features. Recent methods generally perform comparably to the unprotected baseline, with gaps ranging from 4.84\% to 0.16\%. DuetFace performs best, but offers no protection against reconstruction attacks. InvFace achieves a marginal gap of 0.97\%, on par with the leading SOTAs. This represents a favorable trade-off, as InvFace provides substantially stronger protection, as shown in Secs.~\ref{subsec:exp-feature-recon} and~\ref{subsec:exp-semantic-recon}.

\subsection{Visual Privacy}
\label{subsec:exp-visual-privacy}

Fundamentally, PPFR requires $\hat{R}$, which denotes a generic protected representation in the following, to obscure facial appearance from human view. For comparison, we visualize $\hat{R}$ produced by InvFace and 8 recent PPFR SOTAs. For methods yielding non-image $\hat{R}$, \eg, frequency components or latents, we map them back to the image domain using their native transformations. 

\noindent \textbf{Visualization.} Results are shown in Fig.~\ref{fig:compare_SOTAs}(a). DuetFace and ProFace provide slightly inferior protection, as facial details such as contours remain discernible. Nonetheless, all methods generally conceal visual cues effectively. InvFace produces a $\hat{R}$ that appears entirely as a blurred, unstructured purple pattern, visually resembling pure noise and thereby effectively satisfying visual privacy.

\subsection{Protection Against Feature Reconstruction}
\label{subsec:exp-feature-recon}

\noindent \textbf{Threat Model.} Following prior work, we instantiate the feature-based reconstruction attack in Eq.~\ref{eq:generic-attack-goal} by training a U-Net~\citep{ronneberger2015u} $g$ on  the 1.3M-image 
BUPT dataset ~\citep{wang2020mitigating} to recover original images $X$ from $\hat{R}$ using an $\ell_1$ loss.

\noindent \textbf{Results.} Figure~\ref{fig:compare_SOTAs}(b) shows that facial appearance is substantially recovered from most competing representations. PartialFace and MinusFace yield blurred reconstructions, while InvFace produces highly distorted images with barely discernible facial structures. InvFace also achieves the lowest SSIM of 0.44 in  Fig.~\ref{fig:compare_SOTAs}(c), indicating the strongest resistance to reconstruction.

\subsection{Protection Against Semantic Reconstruction}
\label{subsec:exp-semantic-recon}

\begin{figure}[tbp]
  \centering
   \includegraphics[width=0.7\linewidth]{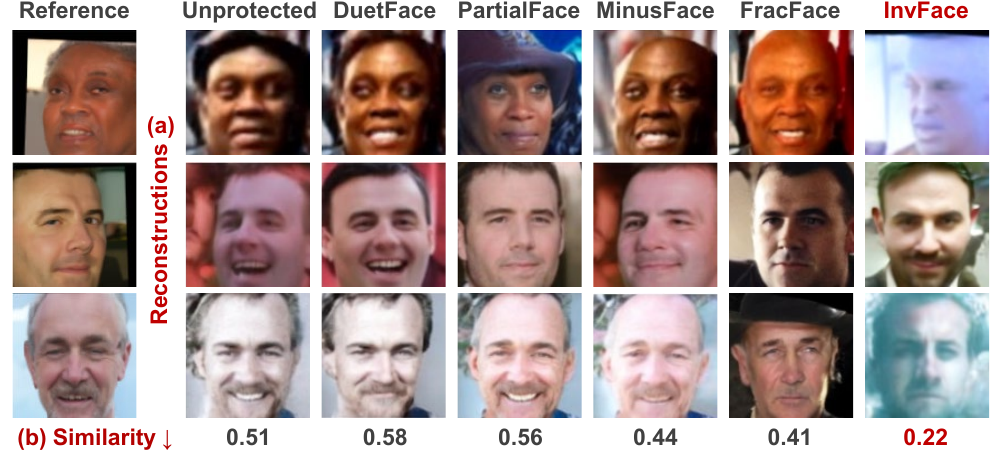}
    \caption{Semantic reconstruction results for InvFace, unprotected baseline, and 4 SOTAs. (a) Reconstructions produced by the attack DM. The baseline and SOTAs generate faces that largely resemble the reference person; InvFace yields visibly mismatched reconstructions. (b) Dataset-averaged cosine similarity. InvFace achieves the lowest similarity. 
    }
   \label{fig:dm-attack}   
   \vspace{-4mm}
\end{figure}

\noindent \textbf{Threat Model.} We further consider semantic  reconstruction~\citep{zhong2025slerpface} as a stronger attack. Rather than  reproducing $X$ pixel by pixel, it seeks to generate any face with the same identity, i.e.,$f(g(\hat{R}))\approx f(X)$. The attacker trains a dedicated FR model  $f_g$ on $\hat{R}$ and uses $f_g(\hat{R})$ to condition a DM. Although optimized for identity discrimination, $f_g(\hat{R})$ may retain residual visual cues beyond identity, such that $I(X;f_g(\hat{R})\mid S)>0$, which facilitate reconstruction. This threat has not been examined in prior studies. We instantiate the attack via IDiff-Face trained on CASIA.

\noindent \textbf{Results.} As shown in Fig.~\ref{fig:dm-attack}(a), reconstructions from the unprotected baseline and evaluated SOTAs largely preserve the reference identity, whereas InvFace produces visibly less similar faces. Quantitatively, InvFace achieves the lowest FR embedding similarity in Fig.~\ref{fig:dm-attack}(b), below the threshold of common FR models, indicating substantially stronger resistance to semantic reconstruction attacks.

Since $f_g(\hat{R})$ is derived from $\hat{R}$, the data processing inequality~\citep{cover1999elements} gives $I(X;f_g(\hat{R})\mid S)\leq I(X;\hat{R}\mid S)$, showing that bounding residual information in $\hat{R}$ limits the information exploitable by this attack. Nevertheless, some attributes, such as skin tone, remain inferable, indicating that learning a strictly identity-only representation remains an open challenge.

\begin{figure}[tbp]
  \centering
   \includegraphics[width=\linewidth]{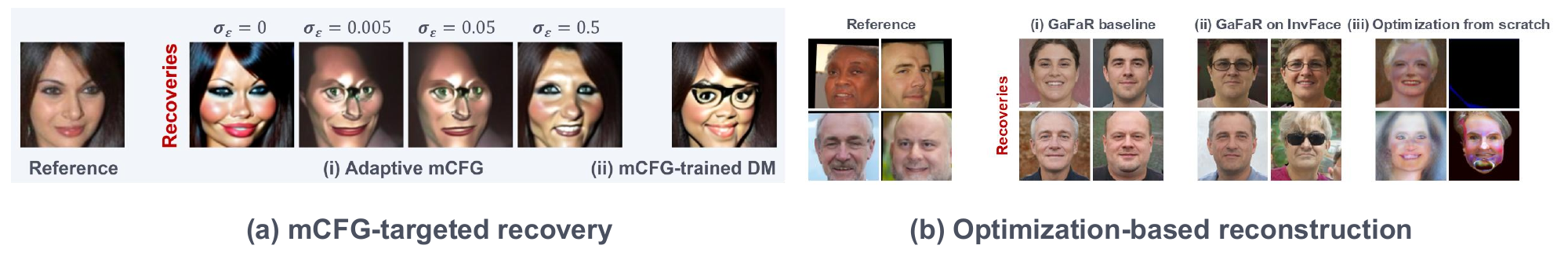}
    \caption{(a) \textbf{mCFG-targeted recovery:} (i) adaptive reversal with Gaussian condition perturbations of standard deviation $\sigma_\varepsilon$, where $\sigma_\varepsilon=0$ grants oracle access to the exact $C$; (ii) a DM trained specifically to reverse mCFG. (b) \textbf{Optimization-based reconstruction:} GaFaR on (i) unprotected and (ii) InvFace-protected representations; (iii) direct EG3D latent optimization to match the target protected representation under white-box access to InvFace.
    }
   \label{fig:additional_exp}   
   \vspace{-4mm}
\end{figure}

\subsection{Protection Against Additional Reconstruction}
\label{subsec:exp-addi-recon}

\noindent \textbf{mCFG-targeted recovery.} Following Sec.~\ref{subsec:method-mcfg}, we first consider an adaptive attacker with full knowledge of the protection DM, guidance scale $\omega$ and unquantized representation $R$. It combines both sampling branches with $\omega$ to reverse the trajectory. Since the exact condition $C$ is extracted from the original image on the client and kept local, the attacker therefore must estimate it. We simulate such condition mismatch by adding Gaussian noise with $\sigma_\varepsilon\in\{0.005,0.05,0.5\}$. We also include $\sigma_\varepsilon=0$ as an oracle setting that grants the attacker the exact $C$, beyond the information available under our threat model. This deliberately favors the attacker by eliminating condition estimation error entirely. Recovery fails across all tested settings (Fig.~\ref{fig:additional_exp}(a)(i)). We further train a dedicated recovery DM specifically to reverse mCFG. Starting from the protected representation, recovery is guided by mCFG and conditioned on the target-specific identity embedding, but still fails to faithfully reconstruct the original image (Fig.~\ref{fig:additional_exp}(a)(ii)).

\noindent\textbf{Optimization-based reconstruction.}
Two attacks that do not require access to $C$ are additionally considered. We adapt GaFaR~\citep{shahreza2023comprehensive} by learning an MLP mapping from the protected representation to the latent space of a pretrained EG3D generator~\citep{chan2022efficient}. Average reconstruction identity similarity drops from $0.43$ for the unprotected baseline to $0.08$ for InvFace (Fig.~\ref{fig:additional_exp}(b)(i,ii)). With white-box access to InvFace, optimization from scratch~\citep{zhong2025slerpface} starts from a randomly initialized EG3D latent to minimize the discrepancy between the protected representations of the generated and target images. This attack likewise fails to recover the target image (Fig.~\ref{fig:additional_exp}(b)(iii)).

\subsection{Noising Strategies}
\label{subsec:exp-noising-strategies}

We show that the proposed identity-distilling inversion improves recognition utility by comparing latents obtained from 4 noising strategies at $T$$=$$500$: $X_T^s$, produced by stochastic forward diffusion, \ie, random noise addition; $X_T^v$ from a vanilla unconditional DM; $X_T^\emptyset$ from identity-distilling inversion alone; and the mCFG-inverted latent $X_T^m$. 

Results are reported in Tab.~\ref{tab:noise-compare}. $X_T^s$ yields no utility, as stochastic corruption destroys identity. $X_T^v$ remains unsatisfactory as it may retain identity globally, yet not in an FR-accessible form, as discussed in Sec.~\ref{subsec:method-inversion}. $X_T^\emptyset$ achieves high utility, which is further improved by mCFG in $X_T^m$.

\subsection{Ablation Study}
\label{subsec:exp-ablation}

\begin{table}[tbp]
\centering
\begin{minipage}[t]{0.49\linewidth}
\centering
\caption{
Recognition utility under different noising strategies on CASIA-WebFace.}
\label{tab:noise-compare}

\small
\resizebox{\linewidth}{!}{%
  \setlength{\tabcolsep}{5pt}
    \begin{tabular}{lccccc}
    \toprule
    \textbf{Strategy}                   & \textbf{LFW}   & \textbf{CFP-FP} & \textbf{AgeDB} & \textbf{CPLFW} & \textbf{CALFW}  \\
    \midrule
    $X$          & 99.40 & 96.91   & 94.77  & 89.72 & 93.40    \\
    \midrule
    $X_T^s$ & 51.10  & 49.70    & 50.75 & 50.30  & 50.25    \\
    $X_T^v$ & 85.01  & 74.68    & 76.23  & 71.29 & 78.10    \\
    $X_T^\emptyset$      & 98.20 & 86.21   & 89.80 & 82.90   & 91.53    \\
    \rowcolor{gray!15} $X_T^m$      & 99.23 & 91.96  & 94.20 & 85.95 & 93.98 \\
    \bottomrule
    \end{tabular}
}

\end{minipage}%
%
\hfill
\begin{minipage}[t]{0.49\linewidth}
  \centering
    \caption{Ablation study on recognition utility.}
\label{tab:ablation}
  \small
  \resizebox{\linewidth}{!}{%
  \setlength{\tabcolsep}{4pt}%
  \begin{tabular}{lccccc}
    \toprule
    \textbf{Settings} & \textbf{LFW} & \textbf{CFP-FP} & \textbf{AgeDB} & \textbf{CPLFW} & \textbf{CALFW} \\
    \midrule
    w/o Quant    & 99.23 & 92.19 & 94.30 & 85.92 & 94.18 \\
    \midrule
    $T=250$      & 99.17 & 91.94 & 92.57 & 85.72 & 92.65 \\
    $T=500$      & 98.20 & 86.21 & 89.80 & 82.90 & 91.53 \\
    $T=1000$     & 98.13 & 85.27 & 89.00 & 82.12 & 91.28 \\
    \midrule
    $\omega=1$   & 98.53 & 87.07 & 91.70 & 83.55 & 92.90 \\
    $\omega=3$   & 98.82 & 90.30 & 93.85 & 85.52 & 93.78 \\
    \rowcolor{gray!15} $\omega=5$   & 99.23 & 91.96 & 94.20 & 85.95 & 93.98 \\

    \bottomrule
  \end{tabular}
  }

\end{minipage}%

\end{table}

\begin{figure}[tbp]
  \centering
   \includegraphics[width=0.9\linewidth]{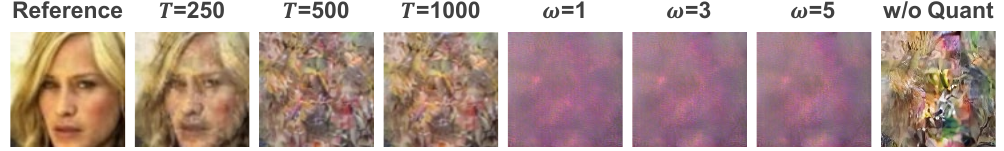}
    \caption{Visualization of protection under different settings. $T$ is ablated without mCFG.
    }
   \label{fig:ablation}   
   \vspace{-4mm}
\end{figure}

We study how diffusion steps $T$, mCFG scale $\omega$ and quantization affect recognition utility in Tab.~\ref{tab:ablation}, and visualize their protection in Fig.~\ref{fig:ablation}. $T$ is ablated without mCFG.

\noindent \textbf{Effect of components.} Overall, a larger $T$, a smaller $\omega$, and quantization favor privacy at utility cost. Most saliently, visual cues in $\hat{R}$ are progressively obscured as $T$ increases and $\hat{R}$ becomes unintelligible at $T$=500, motivating our default choice of $T$=500. The $\hat{R}$ obtained with and without mCFG differ substantially in visual appearance, expected because mCFG disrupts the correspondence between the inversion and sampling trajectories. Removing quantization improves recognition utility, indicating that quantization slightly reduces utility by coarsening the feature granularity of $\hat{R}$. 

\noindent \textbf{Additional analyses.} Due to space limitations, we postpone analyses of computational efficiency and cross-dataset generalization to Appendix C.

\section{Conclusion}
\label{sec:conclusion}

This paper addresses privacy quantification and analysis in transform-based PPFR through a stepwise paradigm that decomposes protection into sequential, auditable transitions. We instantiate it as \textit{InvFace}, which combines identity-distilling diffusion inversion, mirrored classifier-free guidance, and quantization to produce privacy-preserving and visual-obscuring face representations. Under the stated assumptions, InvFace admits information-theoretic bounds on visual disclosure beyond identity and generic reconstruction error. Separately, experiments show performance close to the unprotected baseline and stronger resistance to reconstruction attacks than SOTAs.

\subsection*{AI use statement}

In accordance with the ICLR author guidelines, we disclose our use of generative AI as follows.
We used generative AI tools to refine the writing, assist with LaTeX formatting, and discuss mathematical derivations. We independently conceived the research ideas and designed the methodology. We have reviewed all AI-assisted work. All suggested edits were checked and approved by the authors. We take responsibility for the final content of this work, including text, claims or artifacts produced with the aid of generative AI.

\subsubsection*{Acknowledgments}

This work was supported in part by the National Natural Science Foundation of China (Grant No.~62506080),
in part by the China Postdoctoral Science Foundation (Grant No.~GZC20251072), and in part by Tencent.
\label{page:main-end}

\bibliography{refs/references}
\bibliographystyle{iclr2027_conference}

\clearpage
\appendix
\setcounter{theorem}{0}
\renewcommand{\theHtheorem}{appendix.\arabic{theorem}}

\section{Detailed Experimental Configuration}
\label{sec:supp-exp-setup}

This section describes the datasets, network architectures, training configurations, and evaluation protocols used in our experiments. We first introduce the training and evaluation datasets, and then provide implementation details for the diffusion model (DM), the protected representation, and the face recognition (FR) model.

\subsection{Datasets and Evaluation Protocols}

\noindent \textbf{Training data.} We use the widely adopted MS1Mv2 dataset~\citep{guo2016ms} as the primary training corpus. MS1Mv2 contains approximately 5.8M face images from 85K identities. The identity-conditioned diffusion model is trained on aligned RGB images from MS1Mv2. Each image is paired with a 512-dimensional identity embedding \(C\), extracted by a lightweight MobileFaceNet~\citep{chen2018mobilefacenets} distilled from a pretrained ElasticFace teacher~\citep{boutros2022elasticface}. This embedding serves as the conditioning signal during diffusion training. We additionally use the smaller 1.3M-image BUPT dataset~\citep{wang2020mitigating} and 0.5M-image CASIA-WebFace dataset~\citep{yi2014learning} to train the recovery attacks. 

\noindent \textbf{Evaluation benchmarks.} We evaluate face verification performance on seven public benchmarks. The first group contains five standard pair-based verification datasets: LFW~\citep{huang2008labeled}, CFP-FP~\citep{sengupta2016frontal}, AgeDB-30~\citep{moschoglou2017agedb}, CPLFW~\citep{zheng2018cross}, and CALFW~\citep{zheng2017cross}. LFW mainly measures recognition performance under relatively controlled variations, whereas CFP-FP and CPLFW emphasize large pose differences. AgeDB-30 and CALFW introduce substantial age variations. Following their standard verification protocols, we report the mean verification accuracy obtained through 10-fold cross-validation.

We further evaluate on the large-scale IJB-B~\citep{whitelam2017iarpa} and IJB-C~\citep{maze2018iarpa} benchmarks, which contain approximately 80K and 150K still images and video frames, respectively. Unlike the pair-based benchmarks, IJB-B and IJB-C perform template-to-template verification, where a template may contain multiple images or video frames. We aggregate the image-level features belonging to the same media and subsequently aggregate the media features into a template representation. Performance is measured using the true accept rate at a false accept rate of $10^{-4}$, denoted as TAR@FAR=$10^{-4}$. For a consistent evaluation, all test images are processed by the same protection procedure as the corresponding training data. 

\subsection{Model Architectures}

\noindent \textbf{Latent diffusion model.}
Our DM is an identity-conditioned latent diffusion model built upon the IDiff-Face framework~\citep{boutros2023idiff}. Similar models have been widely adopted for face and human body image
generation~\citep{mi2026steerface, mi2025morphface, xu2026smrabooth, xu2026disco, deandres2025second, deandres2024frcsyn}. It consists of a fixed first-stage autoencoder and a conditional U-Net noise predictor. Given an RGB face image $X$, the pretrained encoder maps it to a compact clean latent representation
$X_0\in\mathbb{R}^{3\times32\times32}$. The encoder and decoder remain frozen throughout diffusion training.

The conditional U-Net takes a noisy latent and a diffusion timestep as input. It has an initial channel width of 96, channel multipliers of $[1,2,2,2]$, and two residual blocks at each resolution. Attention modules are enabled at the last three resolutions. The 512-dimensional identity embedding is projected into a 256-dimensional context representation and incorporated into the U-Net through attention-based conditioning. The U-Net predicts the Gaussian noise added to the clean latent representation.

\noindent \textbf{Face recognition model.}
We employ IR-50~\citep{he2016deep} as the backbone for all recognition experiments and use a 512-dimensional feature embedding. Since the protected representations have a spatial resolution of $32\times32$, we prepend a lightweight input adapter to the original IR-50. Specifically, a transposed convolution with kernel size 4 and stride 4 first maps the $3\times32\times32$ representation to a higher spatial resolution. The resulting feature map is then bilinearly resized to $112\times112$ before being passed to IR-50.

The classification head is implemented using ArcFace~\citep{deng2019arcface}, with a feature scale of $s=64$ and an angular margin of $m=0.5$. The same backbone, input adapter, and classification objective are used across all compared protection settings.

\subsection{Implementation Details}

\noindent \textbf{Preprocessing.}
For DM training, the aligned MS1Mv2 face images are resized to $128\times128$ and converted to RGB tensors. Random horizontal flipping with a probability of $0.5$ is applied as data augmentation. The input values are normalized from $[0,1]$ to $[-1,1]$ before being passed to the fixed latent encoder.

For IJB-B and IJB-C, we align each face to $112\times112$ using the provided five facial landmarks. The remaining verification datasets use their standard aligned images. No test-time horizontal-flip augmentation is used in our main evaluation.

\noindent \textbf{Protected representation generation.}
Given a face image, we first use the frozen VQ-VAE to obtain its clean latent $X_0$. We then progressively move $X_0$ toward an intermediate noisy state through deterministic DDIM inversion using the aforementioned mCFG procedure.

Unless otherwise specified, we perform 10 DDIM inversion updates with an interval of 50 diffusion timesteps between adjacent updates. The guidance strength $\omega$ is 5.0. We then clip the resulting latent values to $[-3,3]$ and uniformly quantize them into 256 levels. The quantized tensor has a spatial shape of $3\times32\times32$ and is used directly as input to the FR model.

\noindent \textbf{Diffusion model training.}
We employ a diffusion process with $1{,}000$ timesteps and a linear noise schedule, where $\beta_t$ increases from $10^{-4}$ to $2\times10^{-2}$. At each training iteration, a timestep and Gaussian noise are sampled independently, and the U-Net is optimized to predict the added noise using the MSE objective.

To support mCFG, we drop the identity condition with probability $0.2$. We additionally apply element-wise dropout with probability $0.25$ to the projected identity context to reduce conditioning overfitting.

The DM is optimized using Adam with an initial learning rate of $10^{-4}$. We employ cosine annealing with warm restarts; the first restart period is 10K iterations, and the period doubles after each restart. The per-GPU batch size is 64, resulting in an effective batch size of 512 across eight GPUs. The model is trained for 600K iterations using 16-bit mixed precision. We maintain an exponential moving average of the model parameters with a maximum decay of $0.9999$.

\noindent \textbf{Face recognition training.}
Each FR model is trained from scratch for 32 epochs using distributed SGD. We set the batch size to 64, momentum to $0.9$ and the weight decay to $5\times10^{-4}$, with no weight decay applied to batch-normalization parameters. The learning rate is initialized to $0.1$ and reduced by a factor of 10 after epochs 22 and 28.

\section{Additional Theoretical Analysis}

Unless stated otherwise, $t=1,\ldots,T$ indexes consecutive transitions on the fully resolved diffusion grid used in the theoretical derivations, and $X_T$ denotes the state at the terminal diffusion timestamp $T$. Thus, on this full grid, $T$ is also the number of transitions. This convention is distinct from the strided DDIM implementation used for the numerical evaluation, where $L$ denotes the number of outer updates and $t_\ell$ denotes the selected diffusion timestamps.

\subsection{Proof of Theorem 1}
\label{sec:supp-theorem1}

\begin{theorem}
\label{thm:supp-identity-transfer}
Recenter the null condition as the origin, so that $C=\mathbf{0}$ denotes the unconditional branch. Suppose that the conditional noise predictor is differentiable in a neighborhood containing the paired conditional and unconditional trajectories, and that each sampling
transition admits the local first-order model $p_t(x;C)\simeq A_t x+B_tC+d_t$ with nonsingular $A_t$. If both trajectories remain in this neighborhood and the accumulated Taylor and inversion-approximation errors are negligible, then the terminal inverted latents satisfy
\[
X_T^\emptyset \simeq X_T^C+M_C\,C,
\]
where $M_C$ accumulates the condition-induced displacements along the
full inversion trajectory.
\end{theorem}

\begin{proof}[Proof of Theorem~\ref{thm:supp-identity-transfer}]
Let
\[
\eta_t=\sqrt{\bar{\alpha}_t},
\qquad
\tau_t=\sqrt{1-\bar{\alpha}_t}.
\]
Substituting $\hat{X}_0^{(t)}$ into Eq.~(2), a sampling transition can
be rewritten as
\[
\begin{aligned}
p_t(x;C)
&=
\gamma_t x+\lambda_t\boldsymbol{\epsilon}_{\theta}(x,t,C),
\\
\gamma_t
&=\frac{\eta_{t-1}}{\eta_t},
&
\lambda_t
&=\tau_{t-1}-\gamma_t \tau_t.
\end{aligned}
\tag{23}
\]

We assume that the conditional noise predictor is differentiable in a neighborhood containing the paired conditional and unconditional
trajectories. Since each diffusion transition is small, its first-order approximation takes the form
\[
p_t(x;C)
\simeq
A_t x+B_tC+d_t,
\tag{24}
\]
where
\[
A_t=\gamma_t I+\lambda_tJ_{x,t},
\qquad
B_t=\lambda_tJ_{C,t},
\]
and $J_{x,t}$ and $J_{C,t}$ are the local Jacobians of $\boldsymbol{\epsilon}_{\theta}$ with respect to the latent and the condition, respectively. We further assume that $A_t$ is nonsingular and that both trajectories remain within this local region.

Combining Eq.~(24) with the approximate reversibility in Eq.~(4) gives
\[
r_t(y;C)
=
A_t^{-1}(y-B_tC-d_t)+\xi_t(y,C),
\tag{25}
\]
where $\xi_t$ absorbs the Taylor remainder and the inversion approximation error. Suppose that $\|\xi_t(y,C)\|\leq\varepsilon_t$ over the considered region.

Let $X_t^{\emptyset}$ and $X_t^C$ denote inversion trajectories starting from the same $X_0=X$, under the null and identity conditions,
respectively, and define
\[
\delta_t=X_t^{\emptyset}-X_t^C,
\qquad
\delta_0=0.
\]
Applying Eq.~(25) to the two trajectories yields
\[
\delta_t
=
A_t^{-1}\delta_{t-1}
+
A_t^{-1}B_tC
+
\zeta_t,
\tag{26}
\]
where
$\zeta_t=\xi_t(X_{t-1}^{\emptyset},\mathbf{0})
-\xi_t(X_{t-1}^{C},C)$ and
$\|\zeta_t\|\leq2\varepsilon_t$.

For $k<T$, define the transition product
\[
\Phi_{T,k+1}
=
A_T^{-1}A_{T-1}^{-1}\cdots A_{k+1}^{-1},
\qquad
\Phi_{T,T+1}=I.
\]
Unrolling Eq.~(26) along the full inversion trajectory gives
\[
X_T^{\emptyset}-X_T^C
=
\underbrace{
\sum_{k=1}^{T}
\Phi_{T,k+1}A_k^{-1}B_k
}_{M_C}
C
+
\rho_T,
\tag{27}
\]
with
\[
\rho_T
=
\sum_{k=1}^{T}\Phi_{T,k+1}\zeta_k,
\qquad
\|\rho_T\|
\leq
2\sum_{k=1}^{T}
\|\Phi_{T,k+1}\|\varepsilon_k.
\tag{28}
\]
Therefore, when the accumulated local approximation error is small,
\[
X_T^{\emptyset}\simeq X_T^C+M_CC,
\tag{29}
\]
as claimed.
\end{proof}

The matrix $M_C$ has a direct trajectory interpretation: each $B_kC$ is the displacement induced by the identity condition at step $k$,
while $\Phi_{T,k+1}A_k^{-1}$ transports this displacement through the remaining inversion transitions. Thus, $M_CC$ accumulates the
condition-induced identity direction over the complete trajectory. The theorem itself does not require this transformation to be globally
injective; its non-degeneracy on the identity subspace is supported by the recognition results in the main paper.

\subsection{Privacy Analysis of mCFG}
\label{sec:supp-mcfg}

\paragraph{Accumulated mCFG trajectory.}
For a fixed input to the $t$-th inversion step, the update is affine in the predicted noise. Therefore, Eq.~(18) holds exactly before the local approximation:
\[
r_t^{\mathrm{m}}
=
(1+\omega)r_t^{\emptyset}-\omega r_t^C.
\]
Substituting Eq.~(25) gives
\[
r_t^{\mathrm{m}}(y)
\simeq
A_t^{-1}(y-d_t)
+
\omega A_t^{-1}B_tC.
\tag{30}
\]
Repeating the recursion in Eq.~(26), now between the mCFG and unconditional trajectories, yields
\[
X_T^{\mathrm{m}}-X_T^{\emptyset}
\simeq
\omega M_CC.
\tag{31}
\]
Similarly, comparison with the conditioned trajectory gives
\[
X_T^{\mathrm{m}}-X_T^C
\simeq
(1+\omega)M_CC.
\tag{32}
\]
Hence,
\[
X_T^{\mathrm{m}}
\simeq
X_T^{\emptyset}+\omega M_CC
\simeq
X_T^C+(1+\omega)M_CC,
\tag{33}
\]
recovering Eq.~(19). mCFG therefore moves the released latent away from both native inversion branches while amplifying the same identity
direction established in Theorem~1.

\paragraph{Resistance to branch-wise direct recovery.}
We next show why neither native sampling branch retraces the mCFG trajectory. Let $a\in\{0,1\}$ index the unconditional and conditioned
samplers, respectively, such that
\[
p_t^{a}(x)=p_t(x;aC)
\simeq A_tx+aB_tC+d_t.
\]
From Eq.~(30), the corresponding mCFG inversion transition satisfies
\[
X_{t-1}^{\mathrm{m}}
\simeq
A_tX_t^{\mathrm{m}}+d_t-\omega B_tC.
\tag{34}
\]
Consequently, applying either native sampling transition at
$X_t^{\mathrm{m}}$ produces
\[
p_t^{a}(X_t^{\mathrm{m}})-X_{t-1}^{\mathrm{m}}
\simeq
(\omega+a)B_tC.
\tag{35}
\]
Thus, even a single reverse step follows a different trajectory whenever the local identity displacement is nonzero.

For completeness, let
\[
P_a=p_1^{a}\circ\cdots\circ p_T^{a}
\]
denote the complete native sampler, and let $\widetilde{X}_T^a=X_T^{\mathrm{m}}$, $\widetilde{X}_{t-1}^a=p_t^a(\widetilde{X}_t^a)$.
Defining $e_t^a=\widetilde{X}_t^a-X_t^{\mathrm{m}}$ gives
\[
e_{t-1}^a
\simeq
A_te_t^a+(\omega+a)B_tC,
\qquad
e_T^a=0.
\tag{36}
\]
Unrolling this recursion yields
\[
P_a(X_T^{\mathrm{m}})-X
\simeq
(\omega+a)N_CC,
\tag{37}
\]
where
\[
N_C
=
\sum_{k=1}^{T}
\left(A_1A_2\cdots A_{k-1}\right)B_k,
\tag{38}
\]
with the empty product defined as $I$. In particular,
\[
P_{\emptyset}:=P_0,
\qquad
P_C:=P_1.
\]
Therefore,
\[
P_{\emptyset}(X_T^{\mathrm{m}})-X
\simeq
\omega N_CC,
\qquad
P_C(X_T^{\mathrm{m}})-X
\simeq
(1+\omega)N_CC.
\tag{39}
\]
Provided that the accumulated identity displacement $N_CC$ does not vanish or become dominated by the approximation remainder, neither
native branch reconstructs $X$ for $\omega>0$. This formalizes the branch-wise recovery failure observed in Fig.~3(b).

\paragraph{Scope of the privacy claim.}

The above result concerns direct reuse of the native sampling trajectories in Sec.~3.4. For fixed $X$ and $C$, the mCFG trajectory is deterministic. Importantly, its resistance to native-branch recovery arises from trajectory mismatch rather than injected randomness. Specifically, each native sampler retraces its paired inversion trajectory only from the corresponding branch-specific state, whereas the released $X_T^m$ generally matches neither $X_T^\emptyset$ nor $X_T^C$. Direct unconditional or conditional sampling from $X_T^m$ therefore fails to retrace the original trajectory.

We further consider a stronger, adaptive attacker. It may instead construct a reverse process tailored to mCFG by evaluating both branches from the current state and recombining them accordingly. However, since the exact sample-specific condition $C=f_{\mathrm{id}}(X)$ is not released, the attacker must estimate it, e.g., from the released $X_T^m$ using a server-side FR model. Such an estimate will generally differ from the exact $C$ used during protection. Sec.~4.6 evaluates this setting and shows that even a small mismatch in $C$ substantially degrades recovery, making faithful recovery infeasible in our evaluation.

This distinction also clarifies the role of Sec.~3.5. The mCFG analysis characterizes the mismatch with the native sampling trajectories, whereas the quantization analysis bounds the residual information available to downstream attacks. The information and reconstruction bounds in Theorems~2 and~3 do not require the attacker to follow either diffusion branch.

Finally, amplifying $M_CC$ does not necessarily amplify residual private information. Under the ideal identity decomposition
\[
X_T^{\mathrm{m}}=Z+(1+\omega)\phi(S),
\]
where $\phi(S)$ depends only on identity, conditioning on $S$ turns the identity term into a deterministic translation. Hence,
\[
I\!\left(X;Z+(1+\omega)\phi(S)\mid S\right)
=
I(X;Z\mid S).
\tag{40}
\]
mCFG can therefore strengthen the identity-exploitable component without increasing information beyond identity in this ideal case. In
practice, both $C$ and its trajectory transformation may retain sample-specific variations. Rather than assuming these variations away, 
Theorem~2 accounts for these variations through the propagated variance budget $\mathcal B_T$, from which $V_S$ bounds the variance
after clipping and quantization.

\subsection{Proof of Theorem 2}
\label{sec:supp-theorem2}

\begin{theorem}
\label{thm:supp-leakage-bound}
Let $R=X_T^{\mathrm m}\in\mathbb{R}^n$ be the output of a complete mCFG inversion trajectory, with $X_0^{\mathrm m}=X_0$. Write $X_t^{\mathrm m}=F_t(X_{t-1}^{\mathrm m},C)$, where $C=f_{\mathrm{id}}(X)$ and $F_t$ is the implemented transition, including the guidance and schedule coefficients. Suppose that the states, the condition, and the paired differences in Eq.~(42) have finite second moments. Let $V_t$ denote the average coordinate-wise within-identity variance of $X_t^{\mathrm m}$, and let $\rho_t^{\mathrm{st}}$, $\kappa_t^{\mathrm{cond}}$, $\chi_t$, and $\eta_t^{\mathrm{sc}}$ be defined in Eqs.~(43)--(45). Starting from the initial variance, define the propagated budget $\mathcal B_t$ by
\[
\begin{aligned}
\mathcal B_0&=V_0,\\
\mathcal B_t
&=(\rho_t^{\mathrm{st}})^2\mathcal B_{t-1}+\chi_t^2
+2[\eta_t^{\mathrm{sc}}]_+\rho_t^{\mathrm{st}}
\sqrt{\mathcal B_{t-1}}\,\chi_t,\qquad t=1,\ldots,T,\\
V_S&=\left(\sqrt{\mathcal B_T}+\frac{\Delta}{2}\right)^2,
\end{aligned}
\]
where $[a]_+=\max\{a,0\}$. If $R$ is clipped coordinate-wise to $[-B,B]$ and then released as the output $\hat{R}$ of a nearest-neighbor uniform quantizer with step size $\Delta>0$, then
\[
I(X;\hat{R}\mid S)
\leq U_{\Delta}
:=\frac{n}{2}\ln\left[
\frac{\pi e}{6}\left(1+\frac{12V_S}{\Delta^2}\right)\right].
\]
\end{theorem}

\begin{proof}[Proof of Theorem~\ref{thm:supp-leakage-bound}]
We first characterize the within-identity variation of the released representation. For each identity $s$, let $\mu_R(s)=\mathbb{E}[R\mid S=s]$. The average coordinate-wise within-identity variance is
\[
\begin{aligned}
V_{R}
&=
\frac{1}{n}
\mathbb{E}
\left[
\left\|
R-\mathbb{E}[R\mid S]
\right\|_2^2
\right]
\\
&=
\frac{1}{n}
\sum_{j=1}^{n}
\mathbb{E}_{S}
\left[
\operatorname{Var}(R_j\mid S)
\right].
\end{aligned}
\tag{41}
\]

For each transition $F_t$, let $(X_{t-1}^{\mathrm m\prime},C')$ be a conditionally independent copy of $(X_{t-1}^{\mathrm m},C)$ given $S$, and define
\[
\begin{aligned}
\delta_t^{\mathrm{st}}
&=F_t(X_{t-1}^{\mathrm m},C)-F_t(X_{t-1}^{\mathrm m\prime},C),\\
\delta_t^{\mathrm{cond}}
&=F_t(X_{t-1}^{\mathrm m\prime},C)
-F_t(X_{t-1}^{\mathrm m\prime},C').
\end{aligned}
\tag{42}
\]
Their sum is the difference between two actual outputs drawn independently conditional on identity. This construction retains the dependence between the state and condition within each pair. Define the population root-mean-square (RMS) coefficients by
\[
\begin{aligned}
\rho_t^{\mathrm{st}}
&=\left(\frac{\mathbb E\|\delta_t^{\mathrm{st}}\|_2^2}
{\mathbb E\|X_{t-1}^{\mathrm m}-X_{t-1}^{\mathrm m\prime}\|_2^2}\right)^{1/2},\\
\kappa_t^{\mathrm{cond}}
&=\left(\frac{\mathbb E\|\delta_t^{\mathrm{cond}}\|_2^2}
{\mathbb E\|C-C'\|_2^2}\right)^{1/2}.
\end{aligned}
\tag{43}
\]
If a denominator is zero, the corresponding input and output differences vanish almost surely, and we set the coefficient to zero. These coefficients describe mean-square sensitivity under the fixed source distribution and protection configuration. Write
\[
\begin{aligned}
Z_t&=X_t^{\mathrm m}-\mathbb E[X_t^{\mathrm m}\mid S],
&V_t&=\frac1n\mathbb E\|Z_t\|_2^2,\\
\sigma_C^2&=\mathbb E\|C-\mathbb E[C\mid S]\|_2^2,
&\chi_t&=\frac{\kappa_t^{\mathrm{cond}}\sigma_C}{\sqrt n}.
\end{aligned}
\tag{44}
\]
To retain the interaction between the two differences, define
\[
\eta_t^{\mathrm{sc}}
=\frac{\mathbb E\langle\delta_t^{\mathrm{st}},\delta_t^{\mathrm{cond}}\rangle}
{\sqrt{\mathbb E\|\delta_t^{\mathrm{st}}\|_2^2\,
\mathbb E\|\delta_t^{\mathrm{cond}}\|_2^2}}.
\tag{45}
\]
Cauchy--Schwarz gives $|\eta_t^{\mathrm{sc}}|\leq1$. This coefficient is an uncentered normalized cross moment, with no independence
assumption on the two differences. The superscript distinguishes it from the diffusion schedule coefficient $\eta_t$ used above.

We now propagate the variance budget between consecutive transitions. Given the preceding budget $\mathcal B_{t-1}$, the pairwise variance identity in Eq.~(50) and the RMS definitions bound the state contribution by $(\rho_t^{\mathrm{st}})^2\mathcal B_{t-1}$, while the condition contribution is $\chi_t^2$. Replacing the normalized cross moment by its positive part bounds the interaction term and makes the resulting expression nondecreasing in the preceding budget. We therefore obtain the recursion
\[
\begin{aligned}
\mathcal B_0&=V_0,\\
\mathcal B_t
&=(\rho_t^{\mathrm{st}})^2\mathcal B_{t-1}+\chi_t^2
+2[\eta_t^{\mathrm{sc}}]_+\rho_t^{\mathrm{st}}
\sqrt{\mathcal B_{t-1}}\,\chi_t,
\qquad t=1,\ldots,T.
\end{aligned}
\tag{46}
\]
Starting from the initial variance, this monotonicity ensures that each transition preserves the validity of the propagated budget. Iterating Eq.~(46) to the terminal step gives
\[
\begin{aligned}
\mathcal B_T
&=\left[\prod_{t=1}^{T}(\rho_t^{\mathrm{st}})^2\right]\mathcal B_0\\
&\quad+\sum_{t=1}^{T}
\left[\chi_t^2
+2[\eta_t^{\mathrm{sc}}]_+\rho_t^{\mathrm{st}}
\sqrt{\mathcal B_{t-1}}\,\chi_t\right]
\prod_{j=t+1}^{T}(\rho_j^{\mathrm{st}})^2.
\end{aligned}
\tag{47}
\]
The first term propagates the initial budget, while the sum accumulates the condition and cross contributions through the remaining transitions. The preceding budgets in the sum are evaluated by Eq.~(46), so Eq.~(47) is an exact expansion of the recursion. This terminal budget is then used to account for clipping and quantization.

We next account for clipping. Let
\[
R^{\mathrm c}
=
\operatorname{clip}(R,-B,B).
\tag{48}
\]
Coordinate-wise clipping is nonexpansive, and hence
\[
\left\|
\operatorname{clip}(r_1,-B,B)
-
\operatorname{clip}(r_2,-B,B)
\right\|_2
\leq
\|r_1-r_2\|_2.
\tag{49}
\]
Let $R'$ be a conditionally independent copy of $R$ given $S$. For any random vector $Y$ and its conditionally independent copy
$Y'$ given $S$, the conditional pairwise representation of variance gives
\[
\mathbb{E}
\left[
\left\|
Y-\mathbb{E}[Y\mid S]
\right\|_2^2
\right]
=
\frac{1}{2}
\mathbb{E}
\left[
\|Y-Y'\|_2^2
\right].
\tag{50}
\]
Applying Eq.~(50) before and after clipping, together with Eq.~(49), gives
\[
V_{R^{\mathrm c}}
\leq
V_{R}
\leq\mathcal B_T.
\tag{51}
\]

The released representation is $\hat{R}=Q_{\Delta}(R^{\mathrm c})$. Define the quantization error
\[
E^{\mathrm q}
=
\hat{R}-R^{\mathrm c}.
\tag{52}
\]
For nearest-neighbor uniform quantization,
\[
\left|E_j^{\mathrm q}\right|
\leq
\frac{\Delta}{2},
\qquad
\frac{1}{n}
\mathbb{E}
\left[
\|E^{\mathrm q}\|_2^2
\right]
\leq
\frac{\Delta^2}{4}.
\tag{53}
\]
Since
\[
\hat{R}-\mathbb{E}[\hat{R}\mid S]
=
R^{\mathrm c}-\mathbb{E}[R^{\mathrm c}\mid S]
+
E^{\mathrm q}-\mathbb{E}[E^{\mathrm q}\mid S],
\]
Minkowski's inequality and Eq.~(53) imply
\[
\begin{aligned}
\sqrt{V_{\hat{R}}}
&\leq
\sqrt{V_{R^{\mathrm c}}}
+
\left\{
\frac{1}{n}
\mathbb{E}
\left[
\left\|
E^{\mathrm q}-\mathbb{E}[E^{\mathrm q}\mid S]
\right\|_2^2
\right]
\right\}^{1/2}
\\
&\leq
\sqrt{V_{R^{\mathrm c}}}
+
\left\{
\frac{1}{n}
\mathbb{E}
\left[
\|E^{\mathrm q}\|_2^2
\right]
\right\}^{1/2}
\\
&\leq
\sqrt{\mathcal B_T}
+
\frac{\Delta}{2}.
\end{aligned}
\tag{54}
\]
We therefore define the following upper bound on the within-identity variance after clipping and quantization:
\[
V_S
:=
\left(
\sqrt{\mathcal B_T}
+
\frac{\Delta}{2}
\right)^2,
\tag{55}
\]
for which
\[
V_{\hat{R}}\leq V_S.
\tag{56}
\]

It remains to convert this variance bound into an information bound. Since $\hat{R}$ is discrete,
\[
\begin{aligned}
I(X;\hat{R}\mid S)
&=
H(\hat{R}\mid S)
-
H(\hat{R}\mid X,S)
\\
&\leq
H(\hat{R}\mid S).
\end{aligned}
\tag{57}
\]

To bound the conditional entropy, let
\[
W
\sim
\operatorname{Unif}
\left(
\left[-\frac{\Delta}{2},\frac{\Delta}{2}\right]^n
\right)
\tag{58}
\]
be independent of $(X,S,\hat{R})$, and define
\[
R^{\mathrm{aux}}=\hat{R}+W.
\tag{59}
\]
For each quantization codeword $\hat{r}$, let
\[
\mathcal{C}_{\hat{r}}
=
\hat{r}+
\left[-\frac{\Delta}{2},\frac{\Delta}{2}\right]^n.
\]
These cells have disjoint interiors and volume $\Delta^n$. Thus, for a fixed $S=s$ and $r^{\mathrm{aux}}\in\mathcal{C}_{\hat{r}}$,
\[
p_{R^{\mathrm{aux}}\mid S}
\left(
r^{\mathrm{aux}}\mid s
\right)
=
\frac{
\Pr(\hat{R}=\hat{r}\mid S=s)
}{
\Delta^n
}.
\tag{60}
\]
Integrating over the quantization cells gives
\[
h(R^{\mathrm{aux}}\mid S=s)
=
H(\hat{R}\mid S=s)
+
n\ln\Delta.
\tag{61}
\]
Averaging over $S$ therefore yields
\[
H(\hat{R}\mid S)
=
h(R^{\mathrm{aux}}\mid S)
-
n\ln\Delta.
\tag{62}
\]

For each identity $s$, let
\[
\Sigma_s
=
\operatorname{Cov}
\left(
R^{\mathrm{aux}}\mid S=s
\right).
\]
Since $W$ is independent of $\hat{R}$,
\[
\Sigma_s
=
\operatorname{Cov}
\left(
\hat{R}\mid S=s
\right)
+
\frac{\Delta^2}{12}I.
\tag{63}
\]
Consequently,
\[
\begin{aligned}
\frac{1}{n}
\mathbb{E}_{S}
\left[
\operatorname{tr}(\Sigma_S)
\right]
&=
V_{\hat{R}}
+
\frac{\Delta^2}{12}
\\
&\leq
V_S+\frac{\Delta^2}{12}.
\end{aligned}
\tag{64}
\]

The Gaussian distribution maximizes differential entropy under a fixed covariance. Hence, for every $s$,
\[
h(R^{\mathrm{aux}}\mid S=s)
\leq
\frac{1}{2}
\ln
\left[
(2\pi e)^n\det(\Sigma_s)
\right].
\tag{65}
\]
Moreover, the arithmetic--geometric mean inequality applied to the eigenvalues of $\Sigma_s$ gives
\[
\det(\Sigma_s)
\leq
\left(
\frac{\operatorname{tr}(\Sigma_s)}{n}
\right)^n.
\tag{66}
\]
Combining Eqs.~(65) and (66), averaging over $S$, and applying Jensen's inequality to the concave logarithm, we obtain
\[
\begin{aligned}
h(R^{\mathrm{aux}}\mid S)
&\leq
\frac{n}{2}
\mathbb{E}_{S}
\left[
\ln
\left(
2\pi e
\frac{\operatorname{tr}(\Sigma_S)}{n}
\right)
\right]
\\
&\leq
\frac{n}{2}
\ln
\left(
2\pi e
\frac{
\mathbb{E}_{S}
\left[
\operatorname{tr}(\Sigma_S)
\right]
}{n}
\right)
\\
&\leq
\frac{n}{2}
\ln
\left[
2\pi e
\left(
V_S+\frac{\Delta^2}{12}
\right)
\right].
\end{aligned}
\tag{67}
\]

Finally, combining Eqs.~(57), (62), and (67) gives
\[
\begin{aligned}
I(X;\hat{R}\mid S)
&\leq
\frac{n}{2}
\ln
\left[
2\pi e
\left(
V_S+\frac{\Delta^2}{12}
\right)
\right]
-
n\ln\Delta
\\
&=
\frac{n}{2}
\ln
\left[
\frac{\pi e}{6}
\left(
1+\frac{12V_S}{\Delta^2}
\right)
\right]
\\
&=
U_{\Delta},
\end{aligned}
\tag{68}
\]
as desired. All logarithms are natural, and hence $U_{\Delta}$ is measured in nats.
\end{proof}

\paragraph{Finite-alphabet bound.}
Furthermore, the finite alphabet itself gives a complementary bound. Each coordinate of $\hat{R}$ takes at most $2^b$ values, and hence
\[
I(X;\hat{R}\mid S)
\leq
H(\hat{R})
\leq
nb\ln 2.
\tag{69}
\]
Thus, one may further use
\[
I(X;\hat{R}\mid S)
\leq
\min\left\{U_{\Delta},nb\ln 2\right\}.
\tag{70}
\]
This finite-alphabet refinement is not required for Theorem~2, but can be useful when the bit-depth bound is tighter.

\subsection{Proof of Theorem 3}
\label{sec:supp-theorem3}

\begin{theorem}
\label{thm:supp-reconstruction-bound}
Let $d$ be any non-negative reconstruction fidelity measure, and define the conditional distortion--rate function by
\[
\mathcal{D}_{X\mid S}^{(d)}(u)
=
\inf_{\substack{P_{\widetilde X\mid X,S}:\\
I(X;\widetilde X\mid S)\leq u}}
\mathbb{E}\!\left[d(X,\widetilde X)\right].
\]
Suppose that $\hat{R}$ satisfies the conditions of Theorem~\ref{thm:supp-leakage-bound}. Even when identity $S$ is available to the attacker, the optimal reconstruction satisfies
\[
\inf_g
\mathbb{E}
\left[
d\bigl(X,g(\hat{R},S)\bigr)
\right]
\geq
\mathcal{D}_{X\mid S}^{(d)}(U_{\Delta}).
\]
\end{theorem}

\begin{proof}[Proof of Theorem~\ref{thm:supp-reconstruction-bound}]
We first translate the information budget in Theorem~2 into the attack-agnostic reconstruction bound stated in Theorem~3. For a non-negative reconstruction fidelity measure $d$, define
\[
\mathcal{D}_{X\mid S}^{(d)}(u)
=
\inf_{\substack{P_{\widetilde{X}\mid X,S}:\\
I(X;\widetilde{X}\mid S)\leq u}}
\mathbb{E}
\left[
d(X,\widetilde{X})
\right].
\tag{71}
\]
Thus, $\mathcal{D}_{X\mid S}^{(d)}(u)$ is the minimum expected distortion over all reconstruction channels containing at most $u$ nats about $X$ beyond $S$. Let an arbitrary attacker produce
\[
\widetilde{X}
=
g(\hat{R},S).
\tag{72}
\]
Conditioned on $S$, the variables form the Markov chain
\[
X
\longrightarrow
\hat{R}
\longrightarrow
\widetilde{X}.
\]
The conditional data-processing inequality and Theorem~2 therefore give
\[
I(X;\widetilde{X}\mid S)
\leq
I(X;\hat{R}\mid S)
\leq
U_{\Delta}.
\tag{73}
\]
Therefore, the channel induced by every $g$ is feasible in Eq.~(71) at $u=U_{\Delta}$, and hence
\[
\mathbb{E}
\left[
d(X,g(\hat{R},S))
\right]
\geq
\mathcal{D}_{X\mid S}^{(d)}(U_{\Delta}).
\tag{74}
\]
Taking the infimum over $g$ gives
\[
\inf_g
\mathbb{E}
\left[
d(X,g(\hat{R},S))
\right]
\geq
\mathcal{D}_{X\mid S}^{(d)}(U_{\Delta}),
\tag{75}
\]
as claimed.
\end{proof}

\paragraph{Feature reconstruction attack.}
We next specialize this result to the pixel-wise objective of the feature reconstruction attack in Sec.~4.4. Let $X$ be represented as
a continuous $n_X$-dimensional vector and define
\[
\mathcal{D}_{\mathrm{rec}}
=
\frac{1}{n_X}
\mathbb{E}
\left[
\|X-\widetilde{X}\|_1
\right].
\tag{76}
\]
Assume that the relevant conditional differential entropies are finite, and let $E^{\mathrm{rec}}=X-\widetilde{X}$. Since translation
by a fixed $\widetilde{X}$ preserves conditional differential entropy,
\[
\begin{aligned}
I(X;\widetilde{X}\mid S)
&=
h(X\mid S)
-
h(X\mid\widetilde{X},S)
\\
&=
h(X\mid S)
-
h(E^{\mathrm{rec}}\mid\widetilde{X},S)
\\
&\geq
h(X\mid S)-h(E^{\mathrm{rec}}).
\end{aligned}
\tag{77}
\]
Let $\ell_j=\mathbb{E}[|E_j^{\mathrm{rec}}|]$. The centered Laplace density maximizes scalar differential entropy under a fixed absolute
first moment, so
\[
h(E_j^{\mathrm{rec}})
\leq
\ln(2e \ell_j).
\tag{78}
\]
By entropy subadditivity and Jensen's inequality,
\[
\begin{aligned}
h(E^{\mathrm{rec}})
&\leq
\sum_{j=1}^{n_X}h(E_j^{\mathrm{rec}})
\\
&\leq
\sum_{j=1}^{n_X}\ln(2e \ell_j)
\\
&\leq
n_X\ln
\left(
\frac{2e}{n_X}
\sum_{j=1}^{n_X}\ell_j
\right)
\\
&=
n_X\ln(2e\mathcal{D}_{\mathrm{rec}}).
\end{aligned}
\tag{79}
\]
Combining Eqs.~(73), (77), and (79) gives
\[
h(X\mid S)
-
n_X\ln(2e\mathcal{D}_{\mathrm{rec}})
\leq
U_{\Delta}.
\tag{80}
\]
Rearranging yields the entropy-explicit bound
\[
\boxed{
\mathcal{D}_{\mathrm{rec}}
\geq
\frac{1}{2e}
\exp
\left(
\frac{h(X\mid S)-U_{\Delta}}{n_X}
\right).
}
\tag{81}
\]

\paragraph{Semantic reconstruction attack.}
Finally, we consider the cosine objective of the semantic reconstruction attack in Sec.~4.5. Let $F_{\mathrm{eval}}$ be the fixed evaluator with $n_f$-dimensional outputs used to measure semantic resemblance, and define the normalized embedding of the original image as
\[
\psi_{\mathrm{o}}
=
\frac{F_{\mathrm{eval}}(X)}
{\|F_{\mathrm{eval}}(X)\|_2}
\in\mathbb{S}^{n_f-1}.
\tag{82}
\]
For the reconstruction $\widetilde{X}=g(\hat{R},S)$, let
\[
\psi_{\mathrm{r}}
=
\frac{F_{\mathrm{eval}}(\widetilde{X})}
{\|F_{\mathrm{eval}}(\widetilde{X})\|_2},
\qquad
\mathcal{D}_{\mathrm{sem}}
=
\mathbb{E}
\left[
1-\psi_{\mathrm{o}}^\top\psi_{\mathrm{r}}
\right].
\tag{83}
\]
Assume that, for almost every $s$, $\psi_{\mathrm{o}}\mid S=s$ admits a density with respect to the surface-area measure on $\mathbb{S}^{n_f-1}$ and that $h_{\mathbb{S}}(\psi_{\mathrm{o}}\mid S)$ is finite. Since $\psi_{\mathrm{o}}$ is determined by $X$ and
$\psi_{\mathrm{r}}$ is determined by $(\hat{R},S)$, conditional data processing gives
\[
I(\psi_{\mathrm{o}};\psi_{\mathrm{r}}\mid S)
\leq
I(X;\hat{R}\mid S)
\leq
U_{\Delta}.
\tag{84}
\]

For any $\kappa>0$, define the auxiliary conditional density
\[
\varphi_{\kappa}
\left(
\psi_{\mathrm{o}}\mid\psi_{\mathrm{r}}
\right)
=
\frac{
\exp
\left(
\kappa\psi_{\mathrm{r}}^\top\psi_{\mathrm{o}}
\right)
}
{\mathcal{Z}_{n_f}(\kappa)},
\tag{85}
\]
where $\mathcal{Z}_{n_f}(\kappa)$ is chosen such that
\[
\int_{\mathbb{S}^{n_f-1}}
\varphi_{\kappa}
\left(
\psi_{\mathrm{o}}\mid\psi_{\mathrm{r}}
\right)
\mathop{}\!d\sigma(\psi_{\mathrm{o}})
=1.
\tag{86}
\]
Rotational symmetry makes $\mathcal{Z}_{n_f}(\kappa)$ independent of
$\psi_{\mathrm{r}}$. The non-negativity of the KL divergence between the conditional density of $\psi_{\mathrm{o}}$ and $\varphi_{\kappa}$ gives
\[
\begin{aligned}
h_{\mathbb{S}}
\left(
\psi_{\mathrm{o}}\mid\psi_{\mathrm{r}},S
\right)
&\leq
-
\mathbb{E}
\left[
\ln
\varphi_{\kappa}
\left(
\psi_{\mathrm{o}}\mid\psi_{\mathrm{r}}
\right)
\right]
\\
&=
\ln\mathcal{Z}_{n_f}(\kappa)
-
\kappa
\mathbb{E}
\left[
\psi_{\mathrm{o}}^\top\psi_{\mathrm{r}}
\right]
\\
&=
\ln\mathcal{Z}_{n_f}(\kappa)
-
\kappa(1-\mathcal{D}_{\mathrm{sem}}).
\end{aligned}
\tag{87}
\]
Consequently,
\[
\begin{aligned}
I(\psi_{\mathrm{o}};\psi_{\mathrm{r}}\mid S)
&=
h_{\mathbb{S}}(\psi_{\mathrm{o}}\mid S)
-
h_{\mathbb{S}}
\left(
\psi_{\mathrm{o}}\mid\psi_{\mathrm{r}},S
\right)
\\
&\geq
h_{\mathbb{S}}(\psi_{\mathrm{o}}\mid S)
-
\ln\mathcal{Z}_{n_f}(\kappa)
+
\kappa
-
\kappa \mathcal{D}_{\mathrm{sem}}.
\end{aligned}
\tag{88}
\]
Combining Eqs.~(84) and (88) and rearranging gives, for every
$\kappa>0$,
\[
\mathcal{D}_{\mathrm{sem}}
\geq
1
-
\frac{
U_{\Delta}
-
h_{\mathbb{S}}(\psi_{\mathrm{o}}\mid S)
+
\ln\mathcal{Z}_{n_f}(\kappa)
}{\kappa}.
\tag{89}
\]
Optimizing over $\kappa$ and using $\mathcal{D}_{\mathrm{sem}}\geq0$ yields
\[
\boxed{
\begin{aligned}
\mathcal{D}_{\mathrm{sem}}
&\geq
\Bigg[
\sup_{\kappa>0}
\Bigg\{
1-
\frac{1}{\kappa}
\Big[
U_{\Delta}
-
h_{\mathbb{S}}(\psi_{\mathrm{o}}\mid S)
\\[-0.2em]
&\hspace{7.2em}
+
\ln\mathcal{Z}_{n_f}(\kappa)
\Big]
\Bigg\}
\Bigg]_+.
\end{aligned}
}
\tag{90}
\]

\subsection{Numerical Evaluation}
\label{sec:supp-numerical}

We numerically evaluate the information bound in Theorem~2 and the explicit reconstruction bounds derived from Theorem~3 on a common identity-balanced subset. After excluding identities with fewer than 8 images, we sample \(K=100\) identities and \(N_s=8\) images per identity.
All statistics weight identities equally. The latent and image dimensions are $n=3072$ and $n_X=49152$, respectively.

For each image, we record the mCFG trajectory along the strided DDIM schedule \(0=t_0<t_1<\cdots<t_L=T\), where $L=10$ is the number of outer inversion updates. Let $F_\ell$ denote the implemented transition from $t_{\ell-1}$ to $t_\ell$. For each ordered same-identity pair $i\ne j$, define
\[
\begin{aligned}
\delta^{\mathrm{st}}_{\ell,s,i,j}
&=F_\ell(X^{\mathrm m}_{s,i,t_{\ell-1}},C_{s,i})
-F_\ell(X^{\mathrm m}_{s,j,t_{\ell-1}},C_{s,i}),\\
\delta^{\mathrm{cond}}_{\ell,s,i,j}
&=F_\ell(X^{\mathrm m}_{s,j,t_{\ell-1}},C_{s,i})
-F_\ell(X^{\mathrm m}_{s,j,t_{\ell-1}},C_{s,j}).
\end{aligned}
\tag{91}
\]
Here $X_{s,i,0}$ is the VQ encoding of image $i$ from identity $s$, and $C_{s,i}=f_{\mathrm{id}}(X_{s,i})$. Theorem~2 applies to
these transitions with the full-grid index $t$ replaced by $\ell$.

\paragraph{Information bound.}
We first estimate the within-identity variation along the recorded trajectories. Let $\widehat{\mathbb E}$ average over all $N_s(N_s-1)=56$ ordered pairs within each identity and then equally over identities. The sample counterparts of Eqs.~(43) and~(45) are
\[
\begin{aligned}
\widehat\rho_\ell^{\mathrm{st}}
&=\left(\frac{\widehat{\mathbb E}\|\delta^{\mathrm{st}}_{\ell,s,i,j}\|_2^2}
{\widehat{\mathbb E}\|X^{\mathrm m}_{s,i,t_{\ell-1}}-X^{\mathrm m}_{s,j,t_{\ell-1}}\|_2^2}\right)^{1/2},\\
\widehat\kappa_\ell^{\mathrm{cond}}
&=\left(\frac{\widehat{\mathbb E}\|\delta^{\mathrm{cond}}_{\ell,s,i,j}\|_2^2}
{\widehat{\mathbb E}\|C_{s,i}-C_{s,j}\|_2^2}\right)^{1/2},\\
\widehat\eta_\ell^{\mathrm{sc}}
&=\frac{\widehat{\mathbb E}\langle\delta^{\mathrm{st}}_{\ell,s,i,j},
\delta^{\mathrm{cond}}_{\ell,s,i,j}\rangle}
{\sqrt{\widehat{\mathbb E}\|\delta^{\mathrm{st}}_{\ell,s,i,j}\|_2^2\,
\widehat{\mathbb E}\|\delta^{\mathrm{cond}}_{\ell,s,i,j}\|_2^2}}.
\end{aligned}
\tag{92}
\]
Using the identity-specific sample means $\overline X^{\mathrm m}_{s,t}=N_s^{-1}\sum_iX^{\mathrm m}_{s,i,t}$ and $\overline C_s=N_s^{-1}\sum_iC_{s,i}$, we estimate
\[
\begin{aligned}
\widehat V_t
&=\frac1K\sum_{s=1}^K\frac1{n(N_s-1)}
\sum_{i=1}^{N_s}\|X^{\mathrm m}_{s,i,t}-\overline X^{\mathrm m}_{s,t}\|_2^2,\\
\widehat\sigma_C^2
&=\frac1K\sum_{s=1}^K\frac1{N_s-1}
\sum_{i=1}^{N_s}\|C_{s,i}-\overline C_s\|_2^2.
\end{aligned}
\tag{93}
\]
Starting from $\widehat{\mathcal B}_{t_0}=\widehat V_0$, we compute
\[
\begin{aligned}
\widehat\chi_\ell
&=\frac{\widehat\kappa_\ell^{\mathrm{cond}}\widehat\sigma_C}{\sqrt n},\\
\widehat{\mathcal B}_{t_\ell}
&=(\widehat\rho_\ell^{\mathrm{st}})^2\widehat{\mathcal B}_{t_{\ell-1}}
+\widehat\chi_\ell^2
+2[\widehat\eta_\ell^{\mathrm{sc}}]_+\widehat\rho_\ell^{\mathrm{st}}
\sqrt{\widehat{\mathcal B}_{t_{\ell-1}}}\,\widehat\chi_\ell,\\
\widehat V_S&=\left(\sqrt{\widehat{\mathcal B}_T}+\frac\Delta2\right)^2.
\end{aligned}
\tag{94}
\]
The terminal budget is obtained by iterating Eq.~(94), or equivalently by the sample counterpart of Eq.~(47) over the $L$
implemented transitions. We then use its quantization-adjusted value $\widehat V_S$ to evaluate the information bound.

The quantizer has \(256\) levels over \([-3,3]\), with \(\Delta=6/255\approx{0.023529}\). Although the stored tensors affinely relabel these codewords into \([-1,1]\), this bijection preserves discrete entropy. We use the original codebook scale for both the variances and the quantization step, obtaining
\[
\begin{aligned}
\widehat U_\Delta
&=
\frac{n}{2}
\ln\left[
\frac{\pi e}{6}
\left(
1+\frac{12\widehat V_S}{\Delta^2}
\right)
\right],
\\
U_{\mathrm{alphabet}}
&=n\ln256.
\end{aligned}
\tag{95}
\]
Following Eq.~(70), we use the smaller of these two budgets,
\[
U_{\mathrm{eff}}
=
\min\{\widehat U_\Delta,U_{\mathrm{alphabet}}\},
\tag{96}
\]
in the reconstruction calculations below. Tab.~\ref{tab:numerical-information-bound} summarizes the propagated terminal budget $\widehat{\mathcal B}_T$, the quantization-adjusted budget $\widehat V_S$, and the corresponding information budgets.

\begin{table}[t]
\centering
\caption{Empirical plug-in evaluation of the information bound formula.}
\label{tab:numerical-information-bound}
\small
\begin{tabular}{lc}
\toprule
\textbf{Quantity} & \textbf{Estimate} \\
\midrule
\(\widehat{\mathcal B}_T\)
& \(0.7105\) \\
\(\widehat V_S\)
& \(0.7304\) \\
\(\widehat U_\Delta\) (nats)
& \(1.5395 \times 10^{4}\) \\
\(U_{\mathrm{alphabet}}\) (nats)
& \(1.7035 \times 10^{4}\) \\
\(U_{\mathrm{eff}}\) (nats)
& \(1.5395\times 10^{4}\) \\
\(\widehat U_\Delta/(n\ln 2)\) (bits/coordinate)
& \(7.2299\) \\
\(U_{\mathrm{eff}}/(n\ln 2)\) (bits/coordinate)
& \(7.2299\) \\
\bottomrule
\end{tabular}
\end{table}

\paragraph{Reconstruction bounds.}
To evaluate the entropy-explicit bounds in Eqs.~(81) and~(90), we estimate the conditional source entropies from real data. For feature
reconstruction, dependencies among image coordinates are difficult to characterize fully. We therefore use an experimental estimate of the
joint conditional entropy, $\widehat h(X\mid S)\approx7299.4757$ nats, for images normalized to $[-1,1]$, consistently with the reconstruction
distortion. Substituting this estimate and $U_{\mathrm{eff}}$ into Eq.~(81) gives
\[
\widehat{\mathcal D}_{\mathrm{rec}}^{\mathrm{LB}}
=\frac1{2e}\exp\left[
\frac{\widehat h(X\mid S)-U_{\mathrm{eff}}}{n_X}\right]
\approx0.1560.
\tag{97}
\]
For semantic reconstruction, we fit a conditional vMF model to the normalized \(n_f\)-dimensional embeddings from the fixed evaluator \(F_{\mathrm{eval}}\), with $n_f=512$. The within-identity concentration is summarized by the sample resultant lengths and their mean,
\[
\widehat{\mathcal R}_s
=
\left\|
\frac{1}{N_s}
\sum_{i=1}^{N_s}\psi_{\mathrm{o},s,i}
\right\|_2,
\qquad
\widehat{\mathcal R}
=
\frac{1}{K}\sum_{s=1}^{K}\widehat{\mathcal R}_s.
\tag{98}
\]
We estimate a concentration shared across identities by solving
\[
A_{n_f}(\widehat\kappa_{\mathrm{fit}})
=
\widehat{\mathcal R},
\qquad
A_{n_f}(\kappa)
=
\frac{I_{n_f/2}(\kappa)}
{I_{n_f/2-1}(\kappa)}.
\tag{99}
\]
This fitted model gives the conditional spherical entropy
\[
\widehat h_{\mathbb S}(\psi_{\mathrm{o}}\mid S)
=
\ln\mathcal Z_{n_f}(\widehat\kappa_{\mathrm{fit}})
-\widehat\kappa_{\mathrm{fit}}\widehat{\mathcal R}.
\tag{100}
\]
Substituting this estimate into Eq.~(90) yields
\[
\widehat{\mathcal D}_{\mathrm{sem}}^{\mathrm{LB}}
=
\left[
\sup_{\kappa>0}
\left\{
1-
\frac{
U_{\mathrm{eff}}
-\widehat h_{\mathbb S}(\psi_{\mathrm{o}}\mid S)
+\ln\mathcal Z_{n_f}(\kappa)
}{\kappa}
\right\}
\right]_+.
\tag{101}
\]
Here $\widehat\kappa_{\mathrm{fit}}$ describes the observed embedding distribution, whereas $\kappa$ is an auxiliary variable used to tighten the reconstruction bound. The two are therefore determined separately. Stable numerical evaluation uses scaled modified Bessel functions for the fitted model and large-$\kappa$ asymptotics for the reconstruction objective when needed.

\begin{table}[t]
\centering
\caption{Model-based numerical instantiation of the two explicit reconstruction lower bounds formulas.}
\label{tab:numerical-reconstruction-bound}
\small
\begin{tabular}{lc}
\toprule
\textbf{Quantity} & \textbf{Estimate} \\
\midrule
\(\widehat h(X\mid S)\) (nats)
& \(7299.4757\) \\
\(\widehat{\mathcal D}_{\mathrm{rec}}^{\mathrm{LB}}\)
& \(0.1560\) \\
\(\widehat h_{\mathbb S}(\psi_{\mathrm{o}}\mid S)\) (nats)
& \(-1096.3529\) \\
\(\widehat{\mathcal D}_{\mathrm{sem}}^{\mathrm{LB}}\)
& \(1.3901\times10^{-27}\) \\
\bottomrule
\end{tabular}
\end{table}

\paragraph{Interpretation.}
These numerical results illustrate how the proposed framework connects measurable trajectory statistics to residual information
and reconstruction limits. While the reported values are empirical and model-based plug-in instantiations rather than finite-sample privacy certificates, the framework provides an explicit and computable basis for quantitative privacy analysis and also guides our choice of inversion endpoint $T$. 

As inversion progresses, the latents become more noise-like and image-specific facial details become harder to discern. Intuitively, one might expect further inversion steps (increasing $T$) to always tighten the information upper bound. However, our numerical estimate reveals a ``sweet point'', where the bound reaches its minimum at around $T=500$ and rises at $T=550$, as shown in Tab.~\ref{tab:numerical-information-bound-different-T}. The stepwise recursion helps explain this reversal. Following Eq.~(46), we can deduce $\mathcal{B}_t-\mathcal{B}_{t-1}=\underbrace{\big[(\rho_t^{\rm st})^2-1\big]\mathcal{B}_{t-1}}_{\text{state contraction term}}+\underbrace{\chi_t^2+2[\eta^{\rm sc}_t]_+\rho_t^{\rm st}\sqrt{\mathcal{B}_{t-1}}\,\chi_t}_{\text{condition \& cross terms}}.$ The state contraction term reduces the preceding variance budget, whereas the condition and cross terms can offset or exceed this reduction. For comparable contraction coefficients, a smaller preceding budget also leaves less variation to be removed. At $T=500$, the condition and cross terms are smaller than the contraction in magnitude ($0.0137$ vs.\ $0.0151$); at $T=550$, they exceed it ($0.0284$ vs.\ $0.0133$), thus increasing the estimated bound. Guided by this stepwise analysis, we select $T=500$, which gives the lowest estimated bound among the evaluated endpoints.

The numerical values depend on empirical statistics and fitted conditional models, whereas the analytical framework accommodates alternative statistical and distortion--rate characterizations. Refinements to these components can therefore strengthen the bounds without changing the underlying analytical structure.

\section{Additional Experimental Studies}
\label{sec:supp-discuss}

\subsection{Ablation Study on MS1Mv2}
\label{sec:supp-ablation-MS1M}

To evaluate whether our findings generalize across datasets, we further examine the effects of the terminal diffusion timestep $T$, the mCFG scale $\omega$, and quantization on recognition utility using FR models trained on MS1Mv2, as reported in Tab.~\ref{tab:ablation_MS1M}.

Overall, the trends observed on MS1Mv2 are consistent with those obtained on CASIA-WebFace in the main paper: increasing $T$ or decreasing $\omega$ reduces recognition utility, whereas removing quantization improves it. These consistent observations suggest that the effects of these design choices remain stable across different training datasets.

\begin{table}[t]
\centering
\caption{Empirical evaluation of the information bound formula at different $T$.}
\label{tab:numerical-information-bound-different-T}
\small
\begin{tabular}{lccc}
\toprule
\textbf{$T$} & \textbf{$\widehat{U}_{\Delta}/(n\ln 2)$(bits/coordinate)} & \textbf{Condition \& cross terms} & \textbf{State contraction term} \\
\midrule
\(50\)& \(7.2620\)& \(0.0090\)& \(-0.0159\) \\
\(250\)& \(7.2465\)& \(0.0047\)& \(-0.0145\) \\
\(450\)& \(7.2314\)& \(0.0143\)& \(-0.0148\) \\
\textbf{500}& \textbf{7.2299}& \textbf{0.0137}& \textbf{-0.0151} \\
\(550\)& \(7.2449\)& \(0.0284\)& \(-0.0133\) \\
\(750\)& \(7.2490\)& \(0.0138\)& \(-0.0138\) \\
\(1000\)& \(7.2623\)& \(0.0147\)& \(-0.0136\) \\
\bottomrule
\end{tabular}
\end{table}

\subsection{Computational Cost}
\label{sec:supp-cost}

Although the terminal diffusion timestep is set to $T=500$ in our default configuration, InvFace does not perform 500 successive inversion updates. We employ a strided DDIM schedule with 10 updates and an interval of 50 diffusion timesteps between adjacent updates. Therefore, $T$ specifies the endpoint of the diffusion trajectory rather than the number of model evaluations.
Under this configuration, protecting one image takes approximately $0.033\,\mathrm{s}$ on a GPU with a peak performance of 35 TFLOPS.

Moreover, the communication overhead remains small. After quantization, each protected representation occupies approximately $3\,\mathrm{KB}$, compared with approximately $48\,\mathrm{KB}$ for the original image in our setting. This corresponds to a $16\times$ reduction in transmitted data relative to transmitting the original image.

\subsection{Additional Example Images}
\label{sec:supp-more-images}

\begin{figure}[tbp]
  \centering
   \includegraphics[width=0.8\linewidth]{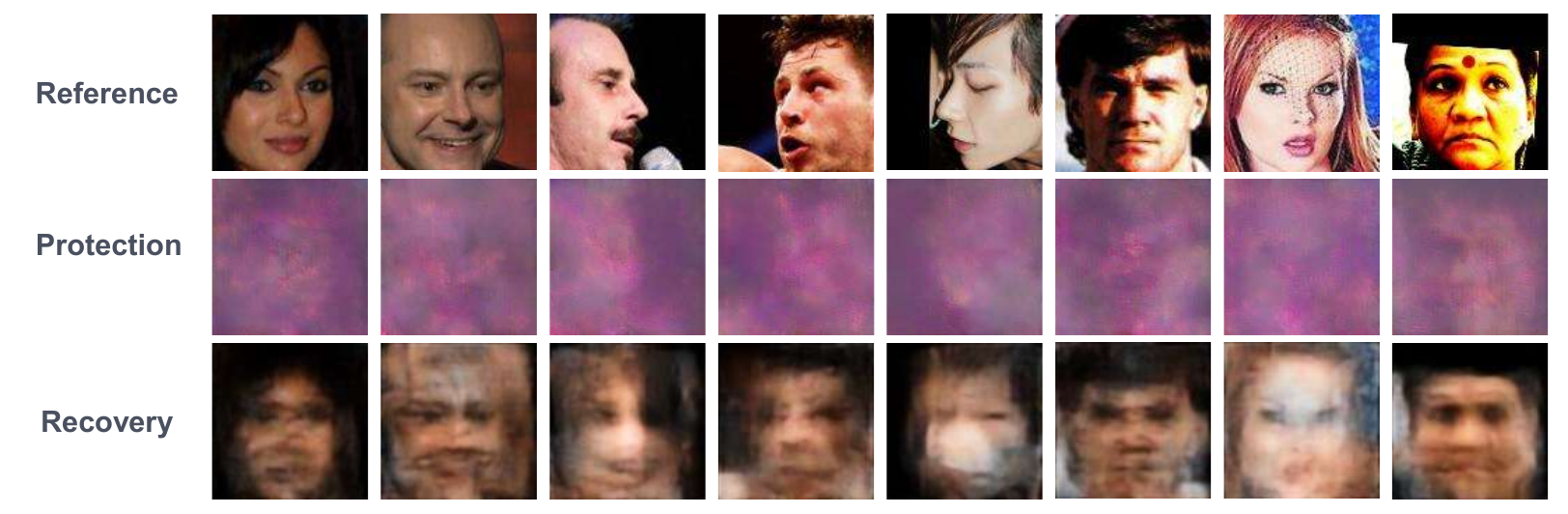}
   \caption{Additional InvFace examples showing protected images and feature reconstructions. 
   }
   \label{fig:more_images}
   \vspace{-2mm}
\end{figure}

To further illustrate the behavior of InvFace across different inputs, we provide additional examples of the protected representations and their reconstructions in Fig.~\ref{fig:more_images}.

\begin{table}[tbp]
  \centering
  \caption{Recognition utility under different $\omega$, $T$, and quantization settings. $T$ is ablated without mCFG. FR models are trained on MS1Mv2.}
  \label{tab:ablation_MS1M}
  \small
  \setlength{\tabcolsep}{4pt}
  \begin{tabular}{lccccc}
    \toprule
    \textbf{Settings} & \textbf{LFW} & \textbf{CFP-FP} & \textbf{AgeDB} & \textbf{CPLFW} & \textbf{CALFW} \\
    \midrule
    $X$      & 99.77 & 98.30 & 97.88 & 92.77 & 96.05 \\
    \midrule
    w/o Quant    & 99.80 & 96.04 & 97.70 & 90.83 & 95.88 \\
    \midrule
    $T=250$      & 99.80 & 96.37 & 97.83 & 91.20 & 95.95 \\
    $T=500$      & 99.68 & 91.93 & 96.87 & 89.33 & 95.38 \\
    $T=1000$     & 99.72 & 90.59 & 96.40 & 88.37 & 95.42 \\
    \midrule
    $\omega=1$   & 99.52 & 93.03 & 96.83 & 89.03 & 95.90 \\
    $\omega=3$   & 99.68 & 95.23 & 97.67 & 90.08 & 95.83 \\
    \rowcolor{gray!15} $\omega=5$   & 99.70 & 96.16 & 97.58 & 90.67 & 95.83  \\

    \bottomrule
  \end{tabular}

\end{table}

\section{Additional Discussion}
\textbf{Comparison with diffusion-based facial privacy methods.} Recent studies, including DiffPrivate, Diff-Privacy, and SD4Privacy~\citep{he2024diff,le2025diffprivate,an2024sd4privacy}, employ diffusion models to generate or modify privacy-protected face images. Although their objectives differ, the protected objects used for downstream tasks remain images. InvFace instead uses diffusion inversion to construct protected representations: the terminal latent is quantized and used directly to train and evaluate a face recognition model, without generating or recovering a face image. This formulation makes the released latent representation the object of both recognition and privacy analysis. 

\section{Ethics Discussion}
\label{sec:supp-ethics}

Our models are trained primarily on MS1Mv2, a refined version of the MS-Celeb-1M (MS1M) dataset released by the InsightFace project and used in ArcFace~\citep{deng2019arcface}. The dataset contains celebrity face images, from which personal attributes may be inferred; its use therefore warrants consideration under the ICLR ethics guidelines. We use MS1Mv2 to support fair and reproducible comparisons because it is a \textit{de facto} standard training dataset for face recognition and is used by most of the methods included in our comparisons~\citep{dai2026fracface,mi2024privacy,mi2023privacy,mi2022duetface,jin2024faceobfuscator,ji2022privacy,yuan2022pro}.

\end{document}